\pdfoutput=1
\documentclass[conference]{IEEEtran}
\IEEEoverridecommandlockouts

\usepackage[T1]{fontenc}
\usepackage[utf8]{inputenc}
\usepackage{cite}
\usepackage{amsmath,amssymb}
\usepackage{graphicx}
\usepackage{booktabs}
\usepackage{array}
\usepackage{tabularx}
\usepackage{xcolor}
\usepackage{tikz}
\usetikzlibrary{arrows.meta,positioning,calc}
\usepackage{microtype}
\usepackage{url}
\usepackage[hidelinks]{hyperref}

\hypersetup{
  pdftitle={Human-Guided Local Robotic Polishing via Joint Motion-Force Representation and Force-Conditioned Imitation Learning},
  pdfauthor={Eunseop Song, JaeYun Sim, Jae Yoon Sim, Yeong Gwang Son, Hyouk Ryeol Choi}
}

\newcommand{\vect}[1]{\mathbf{#1}}
\newcommand{\meas}{\mathrm{meas}}
\newcommand{\FzB}{F_{z}^{B}}
\newcommand{\Jex}{J_{\mathrm{excess}}}
\newcommand{\pmsd}[2]{$#1 \pm #2$}
\newcommand{\Ns}{N\ensuremath{\cdot}s}

\tikzset{
  >={Latex[length=1.5mm,width=1.2mm]},
  blk/.style={draw=black!55, line width=0.4pt, rounded corners=1.2pt, fill=black!4,
              align=center, inner sep=2.5pt, minimum height=7mm, text width=#1},
  blk/.default=3cm,
  pol/.style={blk=#1, dashed, fill=black!9},
  dfont/.style={font=\sffamily\scriptsize},
  imglab/.style={fill=white, fill opacity=0.85, text opacity=1, inner sep=1.6pt,
                 font=\sffamily\scriptsize\bfseries, anchor=north east}
}

\begin{document}

\title{Human-Guided Local Robotic Polishing via Joint Motion--Force Representation and Force-Conditioned Imitation Learning}

\author{Eunseop Song, JaeYun Sim, Jae Yoon Sim, Yeong Gwang Son, and Hyouk Ryeol Choi$^{\dagger}$%
\thanks{$^{\dagger}$Corresponding author.}%
\thanks{Eunseop Song is with the Department of Intelligent Robotics, Sungkyunkwan University, Republic of Korea. JaeYun Sim, Jae Yoon Sim, Yeong Gwang Son, and Hyouk Ryeol Choi are with the School of Mechanical Engineering, Sungkyunkwan University, Republic of Korea.}}

\maketitle
\thispagestyle{plain}
\pagestyle{plain}

\begin{abstract}
Local surface rework requires coordinating tool motion, contact force, and processing time inside a human-selected region. We connect human region specification and hand demonstrations, given with a handheld teaching device, to an executable local polishing skill that is reusable at new in-plane placements. A joint motion--force representation pairs the Cartesian tool pose with the teaching-derived target force on a common time axis. A conditional flow matching policy generates motion--force action sequences from RGB images, tool pose, measured force, and recent force history, and a shared executor turns the generated references into commands for an existing force-feedback controller. Center-relative position learning and an explicit planar direction adapter let the same policy run at registered placements. Three experiments on a UR10 examine execution strategy, force information, and spatial reuse. Rule-based planning, force-inclusive demonstration replay, and the force-conditioned policy each completed the prescribed contact--loaded-pass--exit procedure in all five observed runs; the policy's mean completion time (13.4\,s) was close to replay (12.9\,s) and shorter than that of a separately collected rule cohort (24.8\,s), but with larger run-to-run variation and excess-force exposure. A policy conditioned on measured force had a 15.8\% shorter mean completion interval than a separately trained force-masked policy (15.8\,s versus 18.8\,s), while a pose-only policy with an external force target completed four of five attempts. Applied at shifted and rotated placements without new teaching or retraining, the same policy removed 93.7--100\% of the marker-ink area on average. Rules and replay remain effective for a fixed task, and removal refers to visible ink area, not metal depth, mass, or roughness.
\end{abstract}


\section{Introduction}
\label{sec:intro}

Surface finishing changes the condition of a component through controlled interaction between a tool and its surface. Robotic polishing therefore involves more than reaching a geometric pose: tool contact, feed motion, and processing duration jointly determine the operation. Research on curved-surface polishing accordingly combines tool-path planning with force-controlled processing~\cite{mohsin2019path}, and coverage planning accounts for the contact region produced by the tool and workpiece geometry~\cite{schneyer2023segmentation}.

These approaches organize the uniform coverage of a known surface. Local rework has a different spatial objective: movement and loading are concentrated around a limited target that is selected for each case, while an approach and an exit are retained. In our setting the target is supplied by a person rather than derived from the surface geometry: a person marks the local region, the task is registered to it, and position is expressed relative to the region center. Interactive surface-treatment systems provide a practical precedent for combining human decisions with geometric planning and robot execution~\cite{alt2024robogrind}.

\begin{figure}[t]
\centering
\begin{tikzpicture}
\node[anchor=north west, inner sep=0] (a) at (0,0) {\includegraphics[width=0.4\columnwidth]{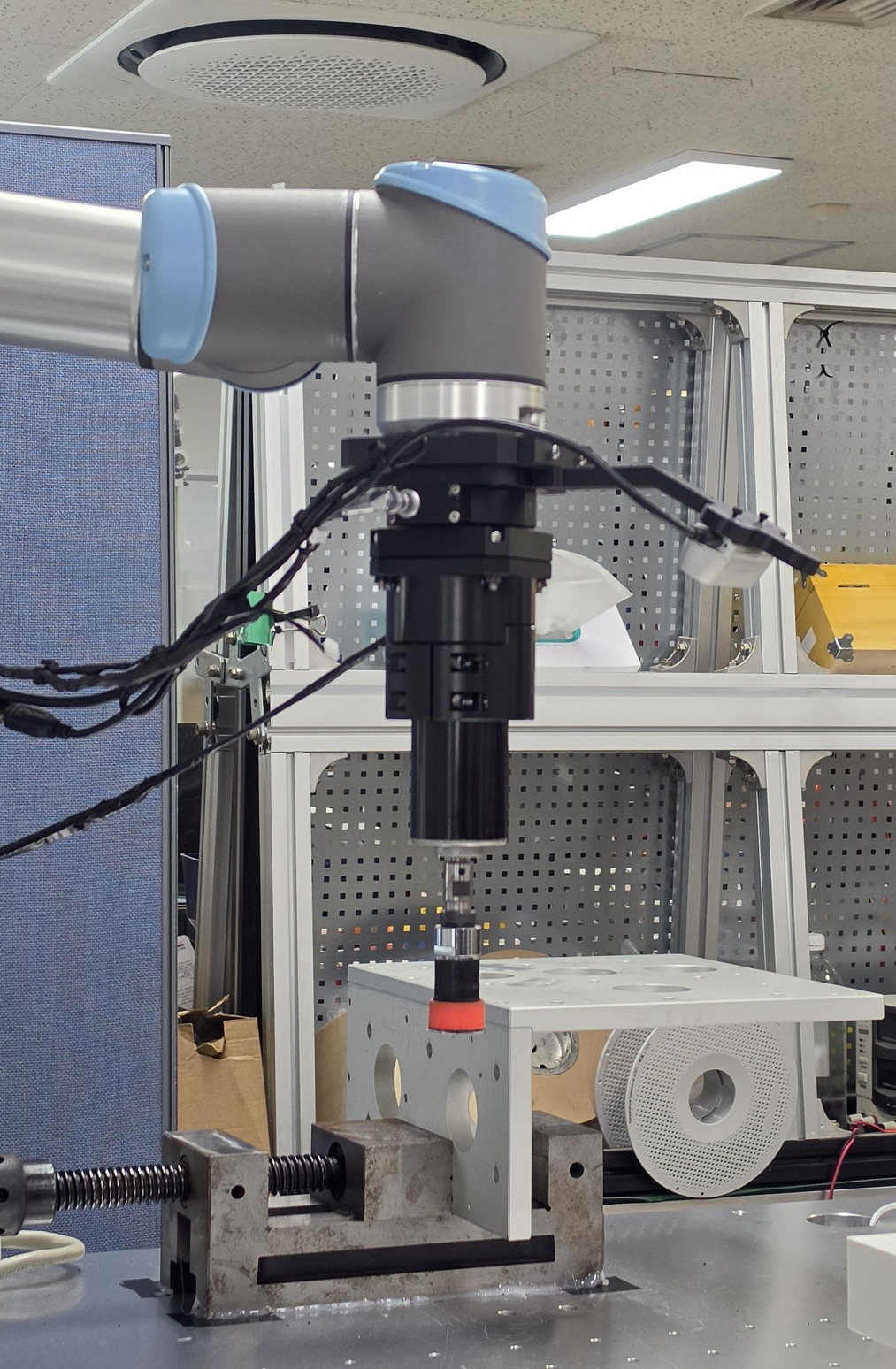}};
\node[anchor=north west, inner sep=0] (b) at ($(a.north east)+(0.012\columnwidth,0)$) {\includegraphics[width=0.586\columnwidth]{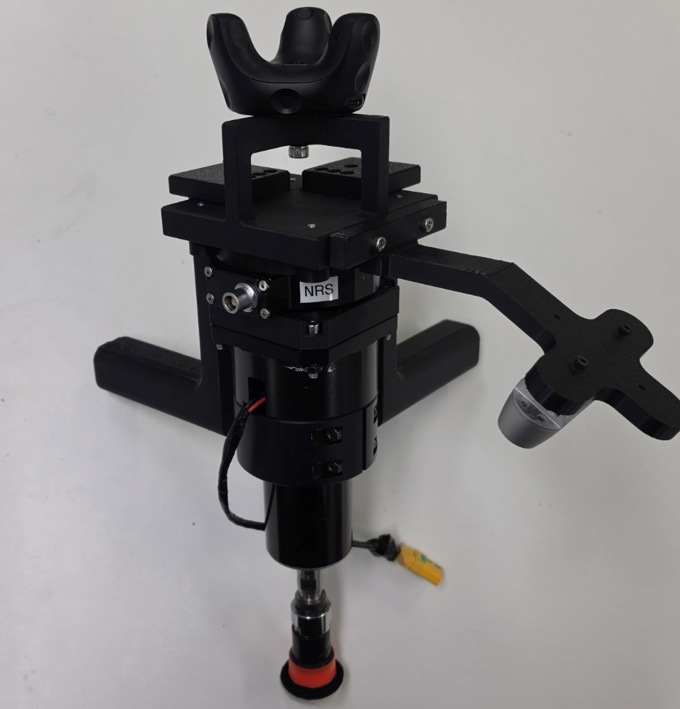}};
\node[anchor=north west, inner sep=0] (c) at ($(a.south west)+(0,-3pt)$) {\includegraphics[width=0.493\columnwidth]{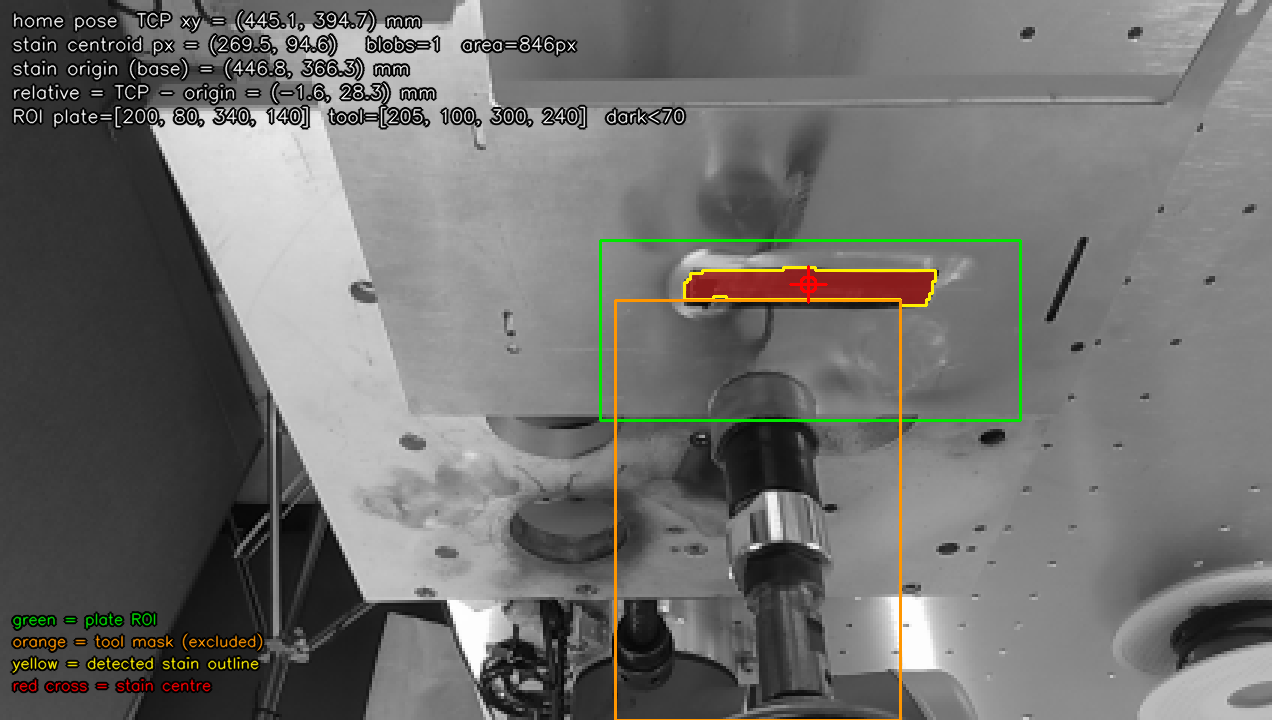}};
\node[anchor=north east, inner sep=0] (d) at ($(b.south east)+(0,-3pt)$) {\includegraphics[width=0.493\columnwidth]{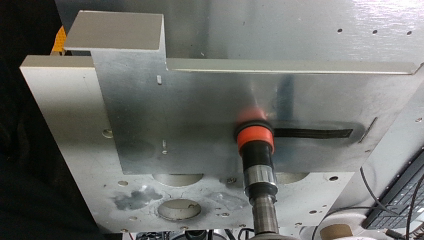}};
\node[imglab] at (a.north east) {(a)};
\node[imglab] at (b.north east) {(b)};
\node[imglab] at (c.north east) {(c)};
\node[imglab] at (d.north east) {(d)};
\begin{scope}[shift={(b.south west)}, x={($(b.south east)-(b.south west)$)}, y={($(b.north west)-(b.south west)$)},
  every node/.style={font=\sffamily\scriptsize, inner sep=1pt, align=center}, line width=0.4pt]
\draw (0.655,0.918) -- (0.56,0.918); \node[anchor=west] at (0.66,0.918) {Vive tracker};
\draw (0.255,0.585) -- (0.30,0.585); \node[anchor=east] at (0.25,0.585) {F/T sensor};
\draw (0.83,0.305) -- (0.80,0.36); \node[anchor=north] at (0.835,0.30) {D435 camera};
\draw (0.335,0.195) -- (0.405,0.225); \node[anchor=east] at (0.33,0.195) {Polishing\\spindle};
\end{scope}
\end{tikzpicture}
\caption{Platform, teaching device, and local task. (a) Robot-mounted processing tool and fixture, photographed before the experiments. (b) Handheld teaching device with a Vive tracker, an AIDIN six-axis force/torque (F/T) sensor, an Intel RealSense D435 camera, and a polishing spindle. (c) Example registration overlay on a camera view of a marked region: plate area (green), excluded tool area (orange), detected mark outline (yellow), and stain center (red cross). It illustrates image registration; it is not a validated micro-scratch detector or an image of the fixed-origin E1 trials. (d) Teaching-camera frame of a demonstration (episode 29).}
\label{fig:platform}
\end{figure}
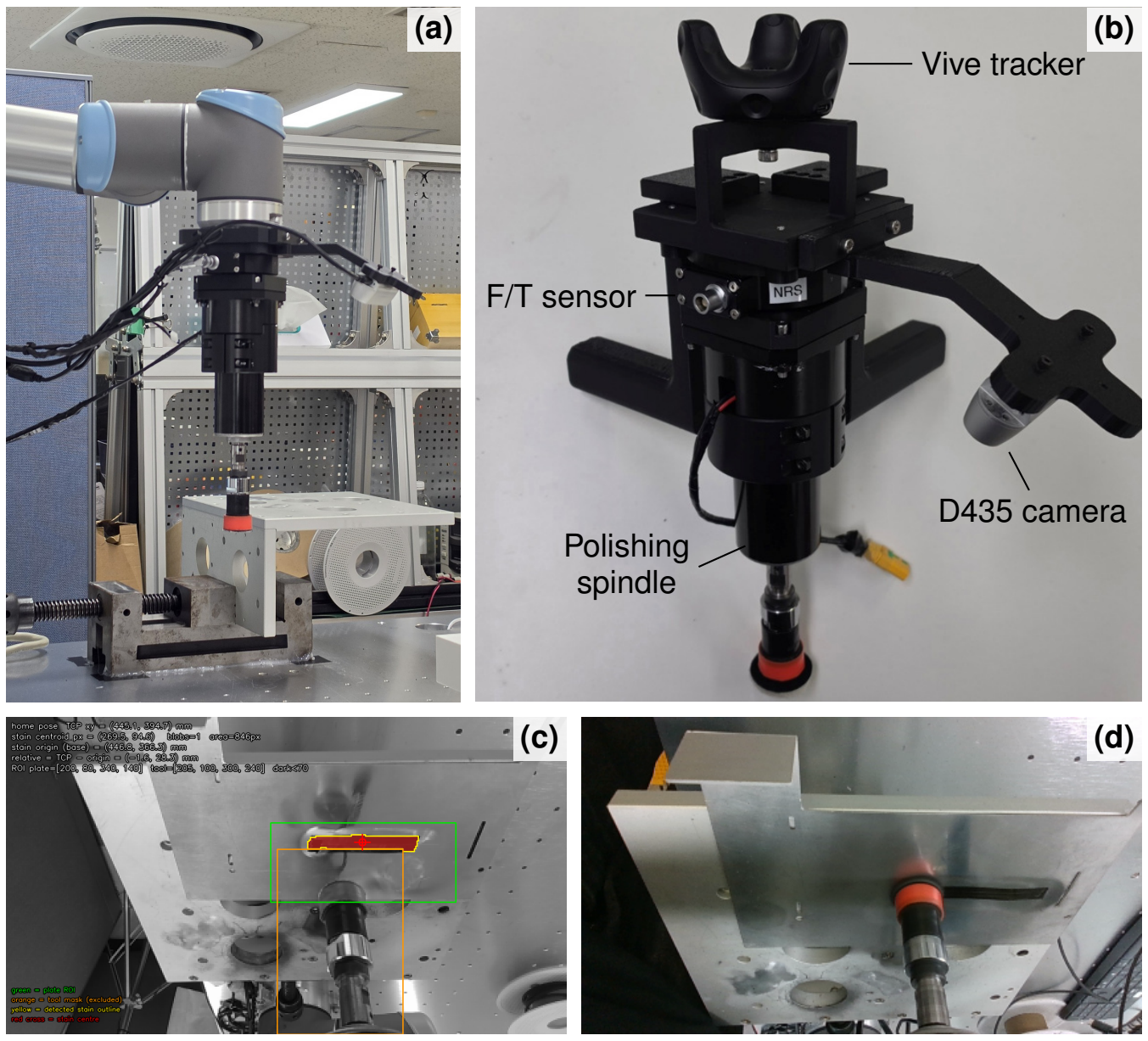

A specified region is, however, an incomplete processing instruction. It does not state where contact begins, which part of the region is traversed under load, how force changes during movement, or how the tool unloads and rises afterward. We supply this information with joint motion--force demonstrations, in which a demonstrator provides tool movement and interaction force on a common time axis.

A demonstration can be replayed, and a rule can prescribe a path and a force recipe, but both fix the sequence in advance. To generate the sequence from the current observation instead, we implement a force-conditioned policy that produces pose--force action sequences from RGB images, tool pose, measured force, and recent force history. Action chunking and diffusion policies motivate predicting a sequence rather than an isolated next action~\cite{zhao2023learning,chi2023diffusion}; we use conditional flow matching~\cite{lipman2023flow} as the generator. A generated sequence is still a reference, not a contact operation: a shared executor turns generated or prescribed references into commands for an existing force-feedback controller, which regulates the physical interaction in every method. Because rules and replay remain legitimate alternatives, we compare the three strategies on the same task rather than assume them unequal.

The resulting system connects four elements: human region specification, which supplies the local target and the reference for stain-centered position learning; joint motion--force demonstration, which supplies time-aligned examples of how the tool moves and loads that target; a force-conditioned policy, which generates a pose--force sequence from the current image, pose, and force history; and a shared executor, which passes the resulting references to the existing force-control system (Fig.~\ref{fig:platform}, Fig.~\ref{fig:system}). Three questions organize the evaluation:
\begin{itemize}
\item \textbf{RQ1:} For the same local task, how do rule-based planning, force-inclusive demonstration replay, and force-conditioned imitation learning differ in procedural completion, completion time, and force use?
\item \textbf{RQ2:} How do learning a target-force sequence and observing measured force at the policy input relate to completion, execution time, phase progression, and force use?
\item \textbf{RQ3:} What image-based stain-area removal is observed when the same policy is applied, without new teaching or retraining, to task regions at different planar positions and directions?
\end{itemize}

The contributions are made at the system and experimental levels:
\begin{enumerate}
\item A local polishing task formulation that links human region specification with time-aligned motion--force demonstrations, including stain-centered position learning and an optional direction-alignment and inverse-restoration path.
\item Observation-conditioned generation and execution of coupled pose--force sequences, in which the policy, data construction, command conditioning, and an existing contact controller form an explicit path from demonstration to robot action.
\item Three complementary evaluations of strategy execution, force-information composition, and spatial reuse, which quantify procedural completion, protocol-specific timing, force use, and image-based ink-area reduction.
\end{enumerate}
These contributions concern the connection between a particular task, representation, generator, and execution interface; we do not claim novelty for the individual encoder, the relative-coordinate operation, or the controller. The experimental surface carries board-marker markings that make the local task observable in RGB. They are not calibrated models of metal scratch depth: metal removal depth, mass, and roughness are not measured, and there is no autonomous defect-completion detector.

\section{Related Work}
\label{sec:related}

\subsection{Robotic Polishing and Human Task Specification}
Surface-treatment planning and contact control address complementary aspects of a finishing operation. Mohsin \emph{et al.}~\cite{mohsin2019path} combine tool-path planning, force-controlled contact, and process-parameter optimization for curved-surface polishing. Schneyer \emph{et al.}~\cite{schneyer2023segmentation} segment freeform geometries into regions with compatible machining strategies and adapt path spacing to the contact area. Zhu \emph{et al.}~\cite{zhu2020robotic} review robotic grinding of complex components and identify accuracy control, compliance control, and cooperative control as its principal challenges. These approaches make geometric planning a substantive baseline: when geometry, material, and process requirements admit a stable recipe, explicit planning can directly express the intended treatment. RoboGrind~\cite{alt2024robogrind} integrates surface scanning, defect identification, interactive robot-program construction, planning, and force-controlled treatment, with user interaction helping to specify and parameterize processing. We use a simpler instruction channel: the person marks or specifies the local region and provides demonstrations, and region registration is separated from learning how to traverse and load the region.

\subsection{Demonstration, Rules, and Replay}
Learning from demonstration provides the methodological background for both replay and learned generation; surveys of the field organize methods by how demonstrations are provided and how a policy is derived from them~\cite{argall2009survey,ravichandar2020recent}. Dynamical movement primitives, for example, encode a demonstrated trajectory as an attractor system that can be reproduced and modulated~\cite{ijspeert2013dynamical}. Rules specify a finite program by composing a path, a force schedule, and phase transitions, while replay preserves an example's motion--force association and timing without fitting a policy. In a repetitive, narrowly specified task, these methods can be sufficient and easier to inspect than a learned generator. Our replay baseline contains force as well as motion, so that the comparison does not mix the value of retaining force demonstrations with the value of generating from observations.

\subsection{Force in Demonstrations, Observations, and Actions}
Kormushev \emph{et al.}~\cite{kormushev2011imitation} teach positional profiles by kinesthetic demonstration and force profiles through a haptic device. DexForce~\cite{chen2025dexforce} measures fingertip forces during kinesthetic demonstrations and constructs force-informed position targets; its diffusion policy observes images and, in the force-enabled condition, measured forces and moments, and the paper ablates these force observations. Handheld interfaces such as UMI~\cite{chi2024universal} collect demonstrations without a robot in the loop, and ForceMimic~\cite{liu2025forcemimic} records motion and wrench with a handheld device; its HybridIL method predicts pose and wrench parameters that are executed with position or hybrid force--position primitives. Admittance visuomotor policy learning~\cite{zhou2024admittance} uses vision, proprioception, and contact force to generate action trajectories and desired contact forces, followed by admittance execution. FoAR~\cite{he2025foar} uses force/torque information and a future-contact predictor to guide reactive refinement of position actions, and Adaptive Compliance Policy~\cite{hou2024adaptive} learns from human demonstrations to adjust compliance over space and time. These works illustrate that force can inform an observation, a learned reference, or a deployment correction (Table~\ref{tab:interfaces}). We treat force in supervision and force in observation as separate design choices and compare them directly.

\begin{table}[t]
\caption{Force interfaces of related methods. ``Not reported'' denotes an input absent from the described policy interface, not proof that the broader system has no such signal.}
\label{tab:interfaces}
\centering
\scriptsize
\setlength{\tabcolsep}{3pt}
\begin{tabularx}{\columnwidth}{@{}l>{\raggedright\arraybackslash}X>{\raggedright\arraybackslash}X>{\raggedright\arraybackslash}X@{}}
\toprule
Method & Policy force observation & Learned action & Execution \\
\midrule
DexForce~\cite{chen2025dexforce} & Forces and moments; ablated & Force-informed fingertip positions & Cartesian impedance \\\addlinespace[1.2pt]
ForceMimic~\cite{liu2025forcemimic} & Not reported in described input & Pose and wrench & Position / hybrid force--position primitives \\\addlinespace[1.2pt]
Admittance policy~\cite{zhou2024admittance} & Contact force & Motion and desired force & Admittance controller \\\addlinespace[1.2pt]
FoAR~\cite{he2025foar} & Force/torque & Position actions; future-contact prediction & Reactive position refinement \\\addlinespace[1.2pt]
Ours (C) & Three force components and history & Tool pose and target force & Shared conditioner and existing force controller \\
\bottomrule
\end{tabularx}
\end{table}

\subsection{Sequence Generation and Contact Regulation}
Behavior cloning maps observations to actions by supervised learning~\cite{pomerleau1989alvinn}, and its prediction errors can compound when the learner reaches states that the demonstrations do not cover~\cite{ross2011reduction}. ACT~\cite{zhao2023learning} predicts action chunks to reduce the effective decision horizon, and Diffusion Policy~\cite{chi2023diffusion} builds on denoising diffusion models~\cite{ho2020denoising} to model a conditional distribution over action sequences that are executed with receding-horizon updates. Flow matching~\cite{lipman2023flow} trains a vector field along a prescribed probability path and generates samples by numerical integration; it has also been adopted as the action generator of recent robot policies~\cite{black2024pi0}. Our image encoder uses the DINOv3 visual representation~\cite{simeoni2025dinov3}, a Vision Transformer backbone~\cite{dosovitskiy2021image}. Choosing a generator determines how sequences are learned and sampled; it does not determine how physical contact is regulated. Impedance control describes how mechanical interaction should respond to motion~\cite{hogan1985impedance}, admittance control uses measured interaction to alter a motion reference through virtual dynamics~\cite{keemink2018admittance}, and hybrid position/force control assigns position and force regulation to complementary task directions~\cite{raibert1981hybrid}. The lower-level controller of our system is an existing element shared within the experimental comparisons.

\section{Problem Formulation and System Overview}
\label{sec:problem}

\subsection{A Local Motion--Force Task}
A region identifies the intended working area, while a skill supplies the temporally related references needed to approach, traverse under load, and exit. Let $\vect{c}=[c_x,c_y]^{\top}$ be a frozen task origin of the selected local region in the robot-base XY plane, in millimeters. At sample $k$, a registered RGB image $I_k$, the Cartesian tool pose $\vect{q}_k=[\vect{p}_k^{\top},\boldsymbol{\rho}_k^{\top}]^{\top}$ (position in millimeters and orientation as a rotation vector in radians), and the measured force $\vect{f}^{\meas}_k$ describe the execution context. An action pairs a future tool pose with a target force,
\begin{equation}
\vect{a}_{k+j}=\begin{bmatrix}\vect{p}^{\mathrm{ref}}_{k+j}\\[1pt] \boldsymbol{\rho}^{\mathrm{ref}}_{k+j}\\[1pt] \vect{f}^{\mathrm{target}}_{k+j}\end{bmatrix}\in\mathbb{R}^{9},\qquad j=0,\dots,H-1,
\label{eq:action}
\end{equation}
where $H$ is the action horizon ($H=128$ samples for the evaluated policies). A local polishing skill is the sequence $A_k=(\vect{a}_k,\dots,\vect{a}_{k+H-1})$ together with its physical sample timing and the task registration used to restore absolute coordinates. Pairing movement and force in one sequence represents when a target load accompanies a location or motion phase. It does not imply that the robot realizes the demonstrated velocity or force at every instant; those also depend on command conditioning, controller dynamics, and the physical contact.

\subsection{Human Guidance and Region Registration}
Human guidance contributes a spatial specification and examples of temporal behavior. For the spatial part, the region is specified through a physical marking or through the region parameters of an experiment. The reference-free registration procedure detects dark pixels within a configured plate area, excludes the tool area, and maps the retained pixels to robot-base XY coordinates using each image's pose-dependent planar homography~\cite{hartley2004multiple}, pooling the mapped points across the registration frames (Fig.~\ref{fig:platform}b). Starting from their coordinate-wise median, four iterations retain the nearest 85\% of the points and update the center, which we call the stain center, by their mean. A singular-value decomposition of the trimmed, centered point cloud supplies the dominant strip axis, whose angle $\theta_{\mathrm{live}}\in[0,\pi)$ is unoriented. The center and the optional angle are frozen together for the episode, and the frozen stain center serves as the task origin $\vect{c}$; an operator-supplied angle is also supported. A center recovered from the visible mark identifies the intended task; it does not estimate defect depth or determine the force schedule.

\begin{figure}[t]
\centering
\begin{tikzpicture}[dfont, node distance=3.5mm]
\node[blk=3.25cm, minimum height=10.4mm] (spec) {\textbf{Human region specification}\\mark / fixed task origin};
\node[blk=3.25cm, minimum height=10.4mm, right=4mm of spec] (teach) {\textbf{Motion--force teaching}\\RGB, pose, force, time};
\node[blk=3.25cm, minimum height=10.4mm, below=of spec] (reg) {\textbf{Task registration}\\center; optional axis alignment};
\node[blk=3.25cm, minimum height=10.4mm, below=of teach] (learn) {\textbf{Dataset and policy learning}\\conditional flow matching};
\coordinate (mid) at ($(reg.south)!0.5!(learn.south)$);
\node[blk=7.07cm, below=4.5mm of mid] (prov) {\textbf{Action provider:} rules R / teaching replay T / policy C\\time-related pose and target-force sequence};
\node[blk=7.07cm, below=of prov] (exec) {\textbf{Shared executor and pose conditioner}\\coordinate restoration, plan connection, command limits};
\node[blk=7.07cm, below=of exec] (ctrl) {\textbf{Existing force controller and robot}\\contact regulation; measured pose and force};
\node[blk=7.07cm, below=of ctrl] (eval) {\textbf{Evaluation:} E1 automatic contact procedure;\\E2 operator outcome; E3 saved-image ink-area reduction};
\draw[->] (spec) -- (reg);
\draw[->] (teach) -- (learn);
\draw[->] (reg.south) -- (reg.south |- prov.north);
\draw[->] (learn.south) -- (learn.south |- prov.north);
\draw[->] (prov) -- (exec);
\draw[->] (exec) -- (ctrl);
\draw[->] (ctrl) -- (eval);
\draw[->] (ctrl.east) -- ++(3.5mm,0) |- (prov.east) node[pos=0.25, right=-0.5pt, rotate=90, anchor=north] {measured observations};
\draw[->, dashed] (eval.west) -- ++(-3.5mm,0) |- (exec.west) node[pos=0.25, left=-0.5pt, rotate=90, anchor=south] {completion finish};
\end{tikzpicture}
\caption{System overview. Solid arrows show data or execution flow. The dashed arrow applies to the automatic finish/hold request of E1; it does not synthesize an exit motion. E2 uses operator termination, and E3 removal is evaluated offline from saved photographs.}
\label{fig:system}
\end{figure}
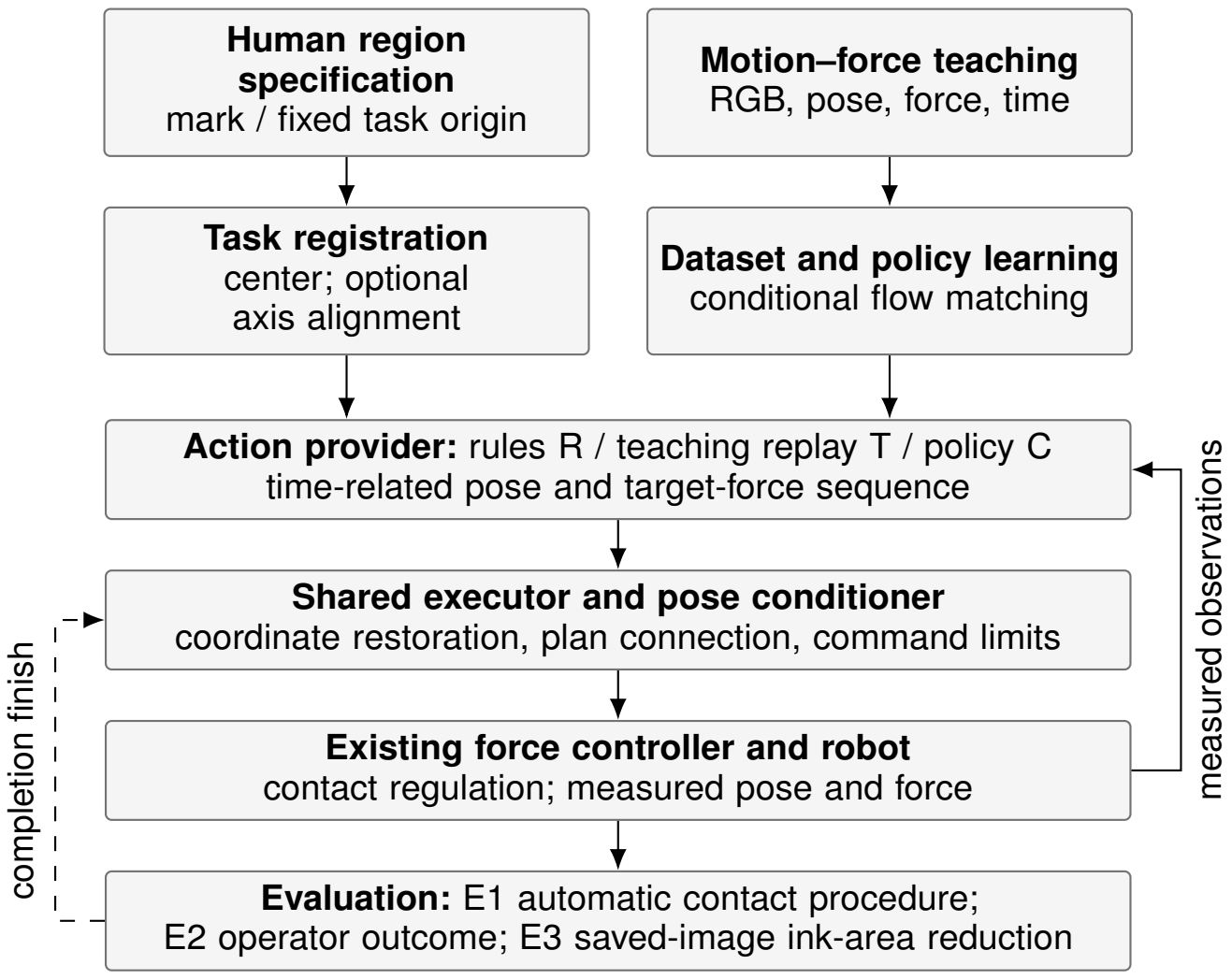

\subsection{Stain-Centered Learning and Direction Transfer}
The representation separates the local movement pattern from its placement on the plate. The training data express observation and action positions relative to the frozen stain center,
\begin{equation}
\tilde{\vect{p}}_k=\begin{bmatrix}p_{k,x}-c_x & p_{k,y}-c_y & p_{k,z}\end{bmatrix}^{\top},\qquad \tilde{\boldsymbol{\rho}}_k=\boldsymbol{\rho}_k ,
\label{eq:center}
\end{equation}
which retains the base-axis orientation and the absolute $z$ coordinate. A single-direction set of demonstrations consequently teaches a center-relative movement pattern in its original reference direction. To transfer that pattern to another in-plane direction, coordinated transformations are applied to observations and actions at inference; the training episodes themselves are not rotated.

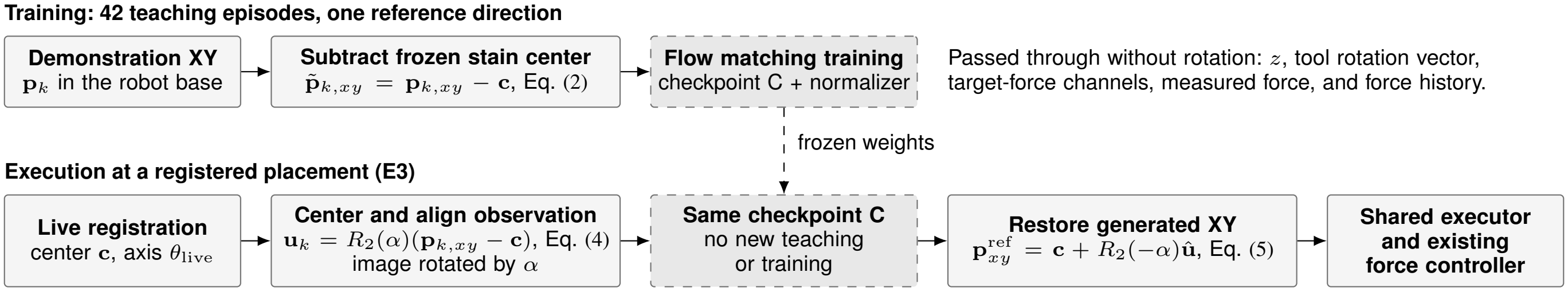
\begin{figure*}[t]
\centering
\begin{tikzpicture}[dfont, node distance=3.4mm]
\node[blk=2.55cm, minimum height=10.6mm] (reg) {\textbf{Live registration}\\center $\vect{c}$, axis $\theta_{\mathrm{live}}$};
\node[blk=3.85cm, minimum height=10.6mm, right=of reg] (aln) {\textbf{Center and align observation}\\$\vect{u}_k=R_2(\alpha)(\vect{p}_{k,xy}-\vect{c})$, Eq.~\eqref{eq:align}\\image rotated by $\alpha$};
\node[pol=2.9cm, minimum height=10.6mm, right=of aln] (polx) {\textbf{Same checkpoint C}\\no new teaching or training};
\node[blk=3.85cm, minimum height=10.6mm, right=of polx] (res) {\textbf{Restore generated XY}\\$\vect{p}^{\mathrm{ref}}_{xy}=\vect{c}+R_2(-\alpha)\hat{\vect{u}}$, Eq.~\eqref{eq:restore}};
\node[blk=2.55cm, minimum height=10.6mm, right=of res] (exe) {\textbf{Shared executor and existing force controller}};
\node[pol=2.9cm, minimum height=8.2mm, above=10mm of polx] (trn) {\textbf{Flow matching training}\\checkpoint C + normalizer};
\node[blk=3.85cm, minimum height=8.2mm] (sub) at (aln |- trn) {\textbf{Subtract frozen stain center}\\$\tilde{\vect{p}}_{k,xy}=\vect{p}_{k,xy}-\vect{c}$, Eq.~\eqref{eq:center}};
\node[blk=2.55cm, minimum height=8.2mm] (dem) at (reg |- trn) {\textbf{Demonstration XY}\\$\vect{p}_k$ in the robot base};
\draw[->] (dem) -- (sub); \draw[->] (sub) -- (trn);
\draw[->] (reg) -- (aln); \draw[->] (aln) -- (polx); \draw[->] (polx) -- (res); \draw[->] (res) -- (exe);
\draw[->, dashed] (trn) -- (polx) node[pos=0.42, right=1pt] {frozen weights};
\node[anchor=south west, inner sep=0pt, font=\sffamily\scriptsize\bfseries] at ($(dem.north west)+(0,1.2mm)$) {Training: 42 teaching episodes, one reference direction};
\node[anchor=south west, inner sep=0pt, font=\sffamily\scriptsize\bfseries] at ($(reg.north west)+(0,1.2mm)$) {Execution at a registered placement (E3)};
\node[anchor=west, inner sep=0pt, text width=6.5cm, align=left] at (res.west |- trn) {Passed through without rotation: $z$, tool rotation vector, target-force channels, measured force, and force history.};
\end{tikzpicture}
\caption{Relative-position logic around the learned policy. Solid boxes are coordinate operations outside the network; dashed boxes are the flow matching policy of Fig.~\ref{fig:policy}, whose architecture and weights are unchanged between training and E3 execution. Direction alignment is enabled for the direction conditions D1 and D2; $\alpha=0$ reduces the path to the translation-relative case.}
\label{fig:adapter}
\end{figure*}

Let $\theta_{\mathrm{ref}}$ denote the base-plane axis associated with the teaching reference direction. The alignment angle and planar rotation are
\begin{equation}
\begin{gathered}
\alpha=\operatorname{wrap}_{\pi}(\theta_{\mathrm{ref}}-\theta_{\mathrm{live}}),\\
\operatorname{wrap}_{\pi}(\delta)=\bigl((\delta+\tfrac{\pi}{2})\bmod\pi\bigr)-\tfrac{\pi}{2},\\
R_2(\alpha)=\begin{bmatrix}\cos\alpha & -\sin\alpha\\ \sin\alpha & \cos\alpha\end{bmatrix},
\end{gathered}
\label{eq:alpha}
\end{equation}
so that $\alpha\in[-\pi/2,\pi/2)$. For an absolute measured XY position $\vect{p}_{k,xy}$, the policy-side position is
\begin{equation}
\vect{u}_k=R_2(\alpha)\,(\vect{p}_{k,xy}-\vect{c}),
\label{eq:align}
\end{equation}
followed by the numerical normalization of the checkpoint. After the policy generates a sequence and the action bounds are inverted, each predicted XY position $\hat{\vect{u}}_{k+j}$ is restored as
\begin{equation}
\vect{p}^{\mathrm{ref}}_{k+j,xy}=\vect{c}+R_2(-\alpha)\,\hat{\vect{u}}_{k+j}.
\label{eq:restore}
\end{equation}
Both the live observation and the generated path thus use the same frozen center and angle (Fig.~\ref{fig:adapter}). The policy image is also rotated in plane about the center of the tool interaction region by the alignment angle, using bilinear interpolation and reflected borders. Only XY position is rotated: $z$, the tool rotation vector, the target-force channels, and the measured-force history retain their conventions. The adapter therefore transfers a planar stroke direction while preserving the learned tool-posture and force interfaces; it is not a full rigid-frame transformation of pose and wrench, and a planar image rotation does not establish complete perspective or lighting invariance. When direction alignment is enabled, the declared reference angle is $132^{\circ}$ and the maximum accepted alignment magnitude is $65^{\circ}$; these are configured operating values, not a measured generalization range. If no live angle is available or the magnitude is exceeded, translation-only operation is retained. Disabling alignment gives $\alpha=0$ and reduces \eqref{eq:align} and \eqref{eq:restore} to a translation-relative path.

\subsection{System Overview and Platform}
Fig.~\ref{fig:system} shows the implemented path from human guidance to evaluation. A provider supplies a time-related pose and target-force sequence using a rule (R), a fixed demonstration (T), or the conditioned generator (C). A common executor restores coordinates, interpolates references, connects plans, and conditions commands; the lower-level controller regulates physical contact using the supplied target force and the measured state; and the evaluation observes the interaction through protocol-specific criteria (Section~\ref{sec:experiments}).

The robot is a UR10 with a robot-mounted processing tool acting on a marked plate (Fig.~\ref{fig:platform}a); the experiment records identify a UR10 CB3 and an AIDIN AFT200-D80 force/torque sensor. Robot execution records the tool center point (TCP) pose from robot feedback and a processed six-axis wrench; the policy uses only the three force components. Demonstrations are given with a handheld teaching device (Fig.~\ref{fig:platform}b), which is described in Section~\ref{sec:data}. The available records do not specify a complete process qualification, including measured spindle speed, material alloy, abrasive grade, or pre/post roughness, which restricts claims about manufacturing outcomes.

\section{Motion--Force Demonstration and Dataset}
\label{sec:data}

\subsection{Teaching and Synchronized Recording}
The demonstrator holds the teaching device of Fig.~\ref{fig:platform}b and performs the local operation by hand. The device carries a Vive tracker, an AIDIN six-axis force/torque sensor, an Intel RealSense D435 camera, and a polishing spindle. The teaching system combines Vive tracking, a calibrated tool-pose publisher, force/torque sensing, and the RealSense RGB stream; its collection interface records six pose components and the first three force components, and the paired data used by the evaluated models have a single RGB camera. A demonstration thus records the approach of the tool, its motion through the working region, and its departure together with the interaction force. The recorded pose refers to the tool rather than to the tracker housing through the nominal rigid chain
\begin{equation}
{}^{B}T_{E}(t)={}^{B}T_{V}\,{}^{V}T_{T}(t)\,{}^{T}T_{E},
\label{eq:chain}
\end{equation}
where $V$ is the tracking frame, $T$ the tracked rigid body, $E$ the tool/TCP frame, and $B$ the robot base. The calibration solves the registration and the tool offset and supports a planar correction and a bounded XY-dependent position residual. The stored 47-sample fit, with a planar correction and a quadratic XY residual, reports a residual RMS that changes from 4.809\,mm to 3.179\,mm; this is a calibration-fit diagnostic, not an independent accuracy test.

The camera observation supplies the common sample time on a nominal 30\,Hz grid. Pose and force are associated through receive-time buffers with a maximum synchronization error parameter of 0.05\,s. These timestamps describe software receipt and pairing; they are not hardware exposure timestamps or the original acquisition times of the force sensor.

\subsection{Force Processing}
The teaching force is published after sensor decoding and sign convention, startup mean zeroing, filtering, and gravity compensation; the recorder then filters the force in its native axes, with an exponential moving average of coefficient 0.2 in the representative episode. The stored pose is processed by Hampel filtering and difference-regularized smoothing. For learning, a derived copy of the dataset sets negative native $F_z$ values to zero and sets all three force components to zero wherever the stored height exceeds 175\,mm, while signed $F_x$ and $F_y$ remain unchanged in the other samples; the same rules apply to observation and action force fields. This height rule is an offline preprocessing convention tied to the stored coordinate system, not a real-time contact detector, and learning nonnegative $F_z$ targets does not impose a nonnegative output constraint on the generator. The force action derives from the measured teaching interaction, not from an independently recorded human command.

The teaching force is kept in its native axes in the training tensors, whereas the robot feedback is published in robot-base axes and the inference adapter reads the selected robot-force components directly before normalization. A common-frame policy-training ablation was not performed.

\begin{figure}[t]
\centering
\includegraphics[width=\columnwidth]{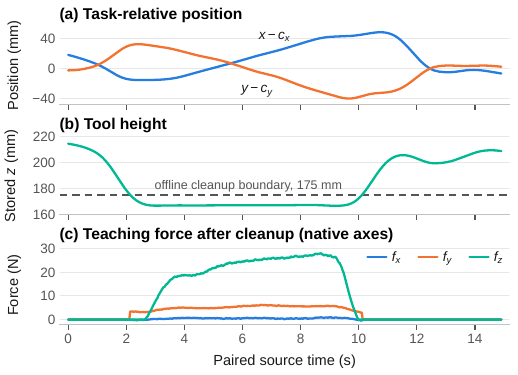}
\caption{Teaching episode 29, the source of the replay baseline, on the original paired source-time axis. XY is task relative, $z$ remains in the stored absolute convention, and force is the native-axis signal after cleanup. The curves pair location, loading, and time; they are not a desired-versus-measured robot force-tracking comparison.}
\label{fig:teaching}
\end{figure}

\subsection{Dataset Construction}
The dataset contains 42 single-camera episodes with 15,963 paired frames, demonstrated in a single direction. Observation and action XY positions are stored relative to the stain center with \eqref{eq:center}. The optimization partition contains 38 episodes and the validation partition four; all windows of an episode remain in its partition. This does not establish independence by operator, material, specimen, or collection session, and no separate held-out demonstration-test split is claimed.

In each epoch the loader draws 50 start indices per episode and constructs a 128-step future sequence. End-of-episode padding repeats the final action and is masked out of the loss. The force history includes the current sample and the preceding samples up to a length of 30; a short initial history is padded on the left with the first available value. A phase sampler upweights the one-second precontact period by a factor of five relative to free and contact periods, using force thresholds of 3.0\,N and 1.2\,N. Normalization bounds are computed from the optimization episodes only. For channel $d$ with stored lower and upper bounds $a_d$ and $b_d$ and a numerical floor $\eta$,
\begin{equation}
\nu_d(x)=2\,\frac{x-a_d}{\max(b_d-a_d,\eta)}-1 .
\label{eq:norm}
\end{equation}

Fig.~\ref{fig:teaching} shows episode 29 (443 paired frames), which is the operator-selected replay source rather than an episode chosen for low error. The transition from approach to loaded movement and then rising motion gives a structured association between location, loading, and time. Replay uses that association directly; learning uses many such future windows as supervision.

\section{Force-Conditioned Motion--Force Policy}
\label{sec:policy}

\subsection{Observation and Action Interface}
For the force-observing model, the observation at index $k$ is
\begin{equation}
o_k=\bigl(I_k,\ \tilde{\vect{q}}_k,\ \vect{f}^{\meas}_k,\ \vect{f}^{\meas}_{k-L+1:k}\bigr),\qquad L=30 .
\label{eq:obs}
\end{equation}
where $\tilde{\vect{q}}_k=[\tilde{\vect{p}}_k^{\top},\tilde{\boldsymbol{\rho}}_k^{\top}]^{\top}$ is the pose with the center-relative position of \eqref{eq:center}. The numerical state has nine components, six Cartesian pose values and three current force values, and the history has shape $30\times3$. Only $F_x$, $F_y$, and $F_z$ enter the observation; the torque channels of the sensor do not. The image is a single RGB view of $424\times240$ pixels. The action target is a normalized $128\times9$ sequence of task-relative position, rotation vector, and teaching-derived target force as in \eqref{eq:action}; this horizon corresponds to approximately 4.27\,s on the nominal 30\,Hz action grid. The policy is not asked to estimate scratch depth, choose an abrasive, or output a separate completion decision.

\begin{figure}[t]
\centering
\begin{tikzpicture}[dfont, node distance=3.5mm and 2.5mm]
\node[blk=2.28cm] (rgb) {\textbf{RGB image}\\$424{\times}240$ pixels};
\node[blk=2.28cm, right=of rgb] (st) {\textbf{State}\\pose (6) + force (3)};
\node[blk=2.28cm, right=of st] (hist) {\textbf{Force history}\\$30{\times}3$};
\node[blk=2.28cm, below=of rgb] (dino) {\textbf{Frozen DINOv3}\\global + TCP ROI\\$512+512$};
\node[blk=2.28cm] (mlp) at (st |- dino) {\textbf{State MLP}\\256};
\node[blk=2.28cm] (gru) at (hist |- dino) {\textbf{One-layer GRU}\\64};
\node[blk=7.42cm, below=4.5mm of mlp |- dino.south] (fuse) {Concatenate and fuse to a 256-dimensional condition};
\node[blk=7.42cm, below=of fuse] (unet) {\textbf{Conditional temporal U-Net}\\noisy action $Z_s$ + flow-time embedding + condition};
\node[blk=7.42cm, below=of unet] (out) {Vector field on $128{\times}9$ actions\\10 flow updates $\rightarrow$ pose--force sequence};
\draw[->] (rgb) -- (dino); \draw[->] (st) -- (mlp); \draw[->] (hist) -- (gru);
\draw[->] (dino.south) -- (dino.south |- fuse.north);
\draw[->] (mlp.south) -- (mlp.south |- fuse.north);
\draw[->] (gru.south) -- (gru.south |- fuse.north);
\draw[->] (fuse) -- (unet); \draw[->] (unet) -- (out);
\end{tikzpicture}
\caption{Force-observing policy configuration (model C). In B, the current-force and history tensors are zeroed after normalization while the history branch remains. A uses a six-dimensional pose state and action and omits the force history.}
\label{fig:policy}
\end{figure}
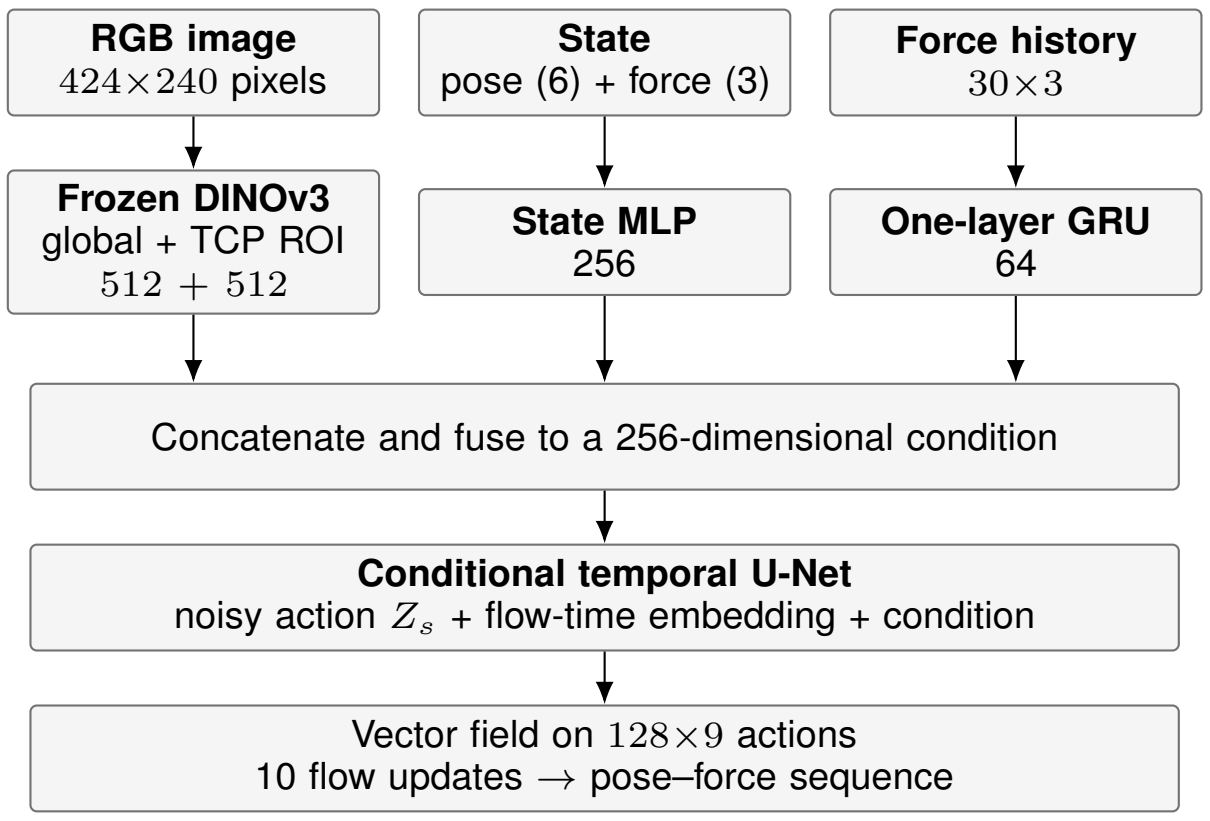

\subsection{Observation Encoder}
The model (Fig.~\ref{fig:policy}) uses a frozen DINOv3 ViT-small patch-16 image backbone~\cite{simeoni2025dinov3,dosovitskiy2021image}, a state MLP, a one-layer force-history GRU~\cite{cho2014learning}, and a fusion MLP. The visual branch combines the global image feature with a feature pooled by attention from a fixed TCP interaction region of interest (ROI), which is constructed internally from reference image dimensions $424\times240$, center $(253,120)$, and an area-fraction parameter of 0.25. The global and ROI features are each projected to 512 components. The ROI is a calibrated interaction-region prior, not an external defect mask and not a prediction of surface damage; no external stain mask is supplied to the policy. The state MLP encodes all nine normalized state components into 256 components, and the GRU, with input dimension three and hidden dimension 64, encodes the force history through its final hidden state. The fused condition $\vect{g}_k=E_{\phi}(o_k)$ is 256-dimensional. The current force thus appears both in the state vector and as the last history sample.

\subsection{Conditional Flow Matching}
Flow matching learns a field that transports a simple noise distribution toward the demonstrated sequence distribution~\cite{lipman2023flow}. Let $A\in\mathbb{R}^{H\times d_a}$ be a demonstrated action chunk after normalization, with $d_a=9$ ($d_a=6$ for the pose-only model introduced below). We independently sample a noise chunk $Z_0\sim\mathcal{N}(0,I)$ of the same shape and a scalar flow time $s\sim\mathcal{U}(\varepsilon,1-\varepsilon)$ with $\varepsilon=10^{-4}$, and form
\begin{equation}
Z_s=(1-s)Z_0+sA,\qquad U=A-Z_0 .
\label{eq:path}
\end{equation}
The vector-field network $v_{\phi}(Z_s,s,\vect{g}_k)$ predicts $U$. The flow time $s$ belongs to a dimensionless generative process and is unrelated to the physical polishing time or the future sample index $j$. With $m_{bj}=1$ when future step $j$ of batch element $b$ has actual episode support and $m_{bj}=0$ when it is padded, the per-batch objective is
\begin{equation}
\mathcal{L}_{\mathrm{FM}}=\frac{\sum_{b,j,d}m_{bj}\bigl[v_{\phi}(Z_s^{b},s_b,\vect{g}_b)_{jd}-(A^{b}-Z_0^{b})_{jd}\bigr]^{2}}{d_a\max\bigl(1,\sum_{b,j}m_{bj}\bigr)} ,
\label{eq:loss}
\end{equation}
where $d$ indexes action coordinates. All valid normalized coordinates contribute to the same mean squared error; there are no additional orientation-geodesic, target-force-tracking, material-removal, or completion losses. The network is a conditional temporal U-Net~\cite{ronneberger2015unet} that operates along the action-sequence dimension; its residual blocks combine temporal convolutions with the observation and flow-time condition, and its convolutional blocks use GroupNorm~\cite{wu2018group} and Mish nonlinearities (Table~\ref{tab:settings}).

\begin{table}[t]
\caption{Architecture and training settings of the evaluated checkpoints.}
\label{tab:settings}
\centering
\footnotesize
\setlength{\tabcolsep}{4pt}
\begin{tabular}{@{}ll@{}}
\toprule
Item & Value \\
\midrule
Backbone / trainable status & DINOv3 ViT-small, patch 16 / frozen \\
State / history / global condition & 256 / 64 / 256 components \\
Temporal U-Net channel widths & 256, 512, 1024 \\
Convolution kernel / groups & 5 / 8 \\
Flow-time embedding & 256 components \\
Action horizon / force history & 128 / 30 samples \\
Loss / flow integration updates & Masked MSE / 10 \\
Optimizer / learning rate & AdamW~\cite{loshchilov2019decoupled} / $10^{-4}$ \\
Weight decay / optimizer betas & $10^{-5}$ / $(0.95, 0.999)$ \\
Batch size / training seed & 12 / 0 \\
Training epochs / warmup & 500 / 10 epochs \\
Learning-rate schedule & Cosine; minimum $10^{-6}$ \\
Gradient norm clip & 1.0 \\
\bottomrule
\end{tabular}
\end{table}

\subsection{Flow Integration and Physical Timing}
At inference, a fresh Gaussian chunk $Z^{(0)}$ is generated. With $N_s=10$ updates of size $\Delta s=1/N_s$, the chunk is updated for $n=0,\dots,N_s-1$ as
\begin{equation}
Z^{(n+1)}=Z^{(n)}+\Delta s\;v_{\phi}\bigl(Z^{(n)},(n+\tfrac{1}{2})\Delta s,\vect{g}_k\bigr).
\label{eq:integrate}
\end{equation}
This is an explicit update with a midpoint flow-time argument; no intermediate state evaluation is computed. The final sequence is denormalized using the stored action bounds, and its relative XY coordinates are restored with \eqref{eq:restore} before execution.

Ten dimensionless flow updates generate one action chunk, whereas the physical reference progresses on the separate 30\,Hz action grid. The inference callback timer is configured at 5\,Hz, and generation is gated by plan age: the nominal stride of 120 action samples corresponds to 4.0\,s. E3 additionally uses a 0.5\,s replanning lead, which gives a configured plan-age threshold of 3.5\,s. These are configured values; actual intervals between completed inference calls were not measured. Online, the adapter retains the most recent 30 force callback values and left-pads an insufficient history; it does not resample them onto an exact one-second clock.

\subsection{Separating Force Output from Force Observation}
Force has two roles in this work. The joint motion--force representation pairs pose and teaching-derived target force on the same action time axis; force-conditioned imitation learning additionally uses the current measured force and the force history as observation conditioning. To distinguish these roles, three models are trained separately on the same episodes (Table~\ref{tab:contracts}). Model A has a six-dimensional pose state and a six-dimensional pose action, with no force-history encoder or force supervision; an external constant 23\,N target is supplied by the execution interface and is not a policy output. Model B retains the nine-dimensional action and the same history architecture as C, but the current-force part of its normalized state and its normalized history tensor are replaced by zeros, both during training and at the inference boundary. Model C retains the measured-force inputs. Because masking is applied after normalization, a zero conditioning value is a neutral network input, not a declaration that the measured force is zero newtons. B is a separately trained model that learns a target-force sequence conditioned on image and pose; it is not C evaluated after an untrained removal of its inputs. In all three conditions the force signal is still used by the common executor, by the lower-level controller, and by the offline phase sampler, so ``force observation off'' refers specifically to the conditioning channels of the policy.

\begin{table}[t]
\caption{Information contracts of the three separately trained models (same 42 episodes; 38 training, four validation). $\mathcal{H}_k=\vect{f}^{\meas}_{k-29:k}$. All conditions retain measured-force feedback in the lower-level controller.}
\label{tab:contracts}
\centering
\footnotesize
\setlength{\tabcolsep}{3.5pt}
\begin{tabular}{@{}llll@{}}
\toprule
Model & Policy observation & Action supervision & Force reference \\
\midrule
A & $I_k$, pose$_k$ & pose$_{k:k+127}$ & External 23\,N \\
B & $I_k$, pose$_k$, $\vect{0}$, $\vect{0}_{30\times3}$ & (pose, $\vect{f}^{\mathrm{target}}$)$_{k:k+127}$ & Policy output \\
C & $I_k$, pose$_k$, $\vect{f}^{\meas}_k$, $\mathcal{H}_k$ & (pose, $\vect{f}^{\mathrm{target}}$)$_{k:k+127}$ & Policy output \\
\bottomrule
\end{tabular}
\end{table}

\subsection{Training and Checkpoint Selection}
Training uses the settings in Table~\ref{tab:settings} and completes 500 epochs per condition. The deployed checkpoints are selected by minimum validation loss, at zero-based epochs 39, 42, and 42 for A, B, and C, with validation losses of 0.049722, 0.069948, and 0.066444. These losses have different action dimensions for A and for B/C and are not task-performance scores: the minimum selects a generative model according to the flow objective, not according to robot task completion. There is one recorded training seed per condition. Five robot repetitions per condition evaluate the execution of that trained model; they do not constitute five independently trained policies.

\section{Robot Execution}
\label{sec:execution}

\subsection{From a Skill Sequence to Robot Commands}
The generated sequence is an upper-level reference whose physical meaning depends on the execution system that samples it, connects new plans, gates force, and transmits commands to the existing controller. The provider interface supplies a time array, pose--force values, a plan identifier, and whether the plan is finite. R supplies a prescribed finite path with a recipe force, T supplies a finite teaching sequence with its original time axis, and C supplies successively generated chunks. Relative XY positions are restored with the frozen task origin before commands are interpreted in robot-base coordinates; in the direction-transfer path, the inverse XY rotation precedes that addition. A timed sampler uses elapsed reference time rather than selecting the closest spatial waypoint. It interpolates position and force linearly and orientation on $SO(3)$, which preserves the association between a source time and its requested pose and force without guaranteeing an identical physical feed velocity.

\subsection{Shared Pose Conditioning and Plan Connection}
The same pose conditioner is applied to all providers. It smooths XYZ with a 35-point moving average and orientation with a quaternion mean. A replacement plan is joined to the preceding reference and velocity over 0.5\,s with the quintic connection weight
\begin{equation}
\beta(\tau)=10\tau^{3}-15\tau^{4}+6\tau^{5},\qquad \tau=\min\bigl(1,(t-t_b)/0.5\bigr),
\label{eq:blend}
\end{equation}
where $t_b$ is the connection start. The conditioner retains its velocity state across replacement plans and bounds the change in commanded velocity. These operations alter the reference presented to the command loop; they are shared processing choices rather than evidence that the generated raw chunks are intrinsically smooth.

\subsection{Command Limits and Contact Gate}
The command loop uses a nominal period of 0.008\,s, corresponding to 125\,Hz. For a scalar translational component, the shared update is
\begin{equation}
\delta x_i=\operatorname{clip}\bigl(\min(1,\kappa\Delta t)(x_i^{\star}-x_i^{\mathrm{cmd}}),\,-v_i^{\max}\Delta t,\,v_i^{\max}\Delta t\bigr),
\label{eq:update}
\end{equation}
followed by acceleration conditioning, where $x_i^{\star}$ is the sampled conditioned reference, $x_i^{\mathrm{cmd}}$ the current command, $v_i^{\max}$ the per-axis speed cap, and $\kappa=15\,\mathrm{s}^{-1}$ the proportional command-update gain; $\Delta t$ is bounded by the nominal control period. The per-axis position speed cap is 10\,mm/s and the angular cap is $40^{\circ}$/s; the acceleration settings are 25\,mm/s$^{2}$ and $100^{\circ}$/s$^{2}$, and the force-command slew limit is 30\,N/s. These are command-processing settings, not measured limits of physical tool speed or contact force.

A contact gate reads the measured robot-base normal force $\FzB$, enters contact at 3.0\,N, and leaves at 1.2\,N. While the gate is off, the requested normal target is suppressed. The tangential force components of the command are set to zero in the evaluated executor. B and C thus learn a three-component force action, but the deployed comparison transmits only its normal-force component as a nonzero target; in C, the three-component measured-force observation can still inform generation.

\subsection{Lower-Level Contact Regulation}
The existing controller receives a Cartesian pose reference and a signed target-force vector and performs its contact-control computation in TCP coordinates. Its underlying admittance implementation defines the position error $e=x_d-x_c$ and the force error $F_d-F_{\mathrm{ext}}$ between the target force and the measured external force, with scalar virtual dynamics
\begin{equation}
M_v\ddot{e}+D_v\dot{e}+K_ve=F_d-F_{\mathrm{ext}},\qquad x_c=x_d-e,
\label{eq:admittance}
\end{equation}
where $x_d$ is the supplied motion reference, $x_c$ the compliant motion output, and $M_v$, $D_v$, and $K_v$ the virtual mass, damping, and stiffness. The deployed controller additionally contains mode-dependent parameter adaptation; it is a shared control asset, and \eqref{eq:admittance} explains its interaction role rather than describing a newly designed controller. The controller-applied target after internal processing is not available as a synchronized time series, so we do not report force-tracking errors.

\subsection{Fixed Providers and Exit}
R and T retain a one-time contact-start synchronization. Before confirmed contact, their approach reference continues to progress up to the prescribed processing boundary; once the contact gate has been sustained for 0.2\,s, the reference clock is aligned to that boundary and the finite strategy then advances with its source timing. This supplies feedback to fixed strategies without learning a policy, whereas C generates its own approach and later chunks from observations. The departure is also provider dependent: R includes a planned zero-force upward segment, T contains the selected teaching exit, and C can generate an exit within its pose--force sequence. There is no learned termination output, and the evaluation does not insert a retraction to make a deficient sequence satisfy the task.

\section{Experiments}
\label{sec:experiments}

\subsection{Overview and Outcome Definitions}
E1 varies the strategy provider (RQ1), E2 separates learning a target force from observing measured force (RQ2), and E3 reuses the same policy C at registered positions and directions and measures ink-area reduction in saved images (RQ3). The three experiments are distinct cohorts with distinct outcome definitions (an automatic contact-procedure criterion in E1, an operator-based outcome in E2, and an image-area metric in E3), which are not pooled into one success statistic. E1 and E2 use center-relative XY coordinates with direction alignment disabled. All reported means and sample standard deviations (SD) use runs as the sample unit. The operator's approximate loading intention during teaching was 20\,N; this intention, the recipe values below, and the measured force distributions are different quantities.

\subsection{E1: Strategy Comparison}
\label{sec:e1}

\subsubsection{Setup}
E1 fixes the tool, fixture, and region, and uses the same origin $\vect{c}=(457.4,375.0)$\,mm for all providers. R is a rule path with a $+18$\,N recipe force. Its path is a rest-to-rest quintic whose peak-feed parameter is set to a dataset-derived feed reference of 14.94\,mm/s, the summed XY distance divided by the summed source time over the stored $z\le175$\,mm intervals of the 42 teaching episodes; this retimes the processing phase to 8.19\,s. T replays the pose, force, and source timing of teaching episode 29 with time scaling 1.0. C is the force-conditioned policy.

\subsubsection{Procedure Criterion and Metrics}
An automatic evaluator recognizes a contact procedure on a fixed 25\,mm-wide XY band between $\vect{b}_0=(445,395)$\,mm and $\vect{b}_1=(487,345)$\,mm, which is 65.3\,mm long and divided into 14 longitudinal segments. The band concerns the TCP center; it is not a measurement of the contact footprint. Completion requires (i) contact confirmed for 0.2\,s; (ii) a continuous, loaded, ordered pass that starts at an end segment and advances through all 14 segments while the TCP stays in the band and the contact gate stays on; and (iii) an exit in which the gate is off and the TCP height satisfies $z(t)\ge z_{\mathrm{work}}+5$\,mm simultaneously for 0.2\,s, where $z_{\mathrm{work}}$ is the time-weighted lower median of the TCP height over the successful pass. The criterion recognizes the specified contact procedure; it does not detect completed material removal.

The completion time is measured from execution start to the first completion; it includes approach and exit and excludes the initial point-to-point motion and the later return. Within the same window $[t_0,t_1]$, the excess-force exposure is
\begin{equation}
\Jex=\int_{t_0}^{t_1}\max\bigl(\FzB(t)-Q_{95},\,0\bigr)\,dt,
\label{eq:jexcess}
\end{equation}
where $Q_{95}=30.81$\,N is an upper reference taken from the episode-balanced, time-weighted teaching force distribution rotated to robot-base axes. It is an empirical analysis reference, not a target force or a damage, safety, or effective-polishing limit.

\subsubsection{Cohorts}
T and C are reported from one session whose 15 planned slots, five per provider, were each executed once in a shuffled block order, with no retry or exclusion. The rule executions of that session are not the reported R cohort: R is reported from a separate collection of five rule executions on a later date, one run followed by four, which uses the dataset-derived feed parameter above. The three reported cohorts were therefore not randomized together in one common block.

\subsubsection{Results}
\begin{figure}[t]
\centering
\includegraphics[width=\columnwidth]{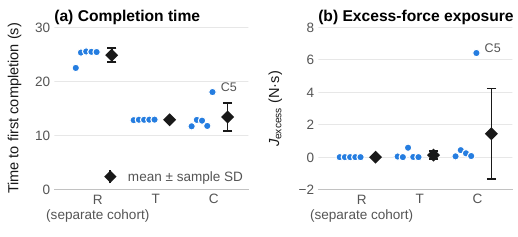}
\caption{E1 individual runs (dots, in run order) and mean $\pm$ sample SD. R is a separately collected cohort, and C5 is the long, high-exposure run of the policy. Bars show dispersion, not confidence intervals.}
\label{fig:e1}
\end{figure}

Table~\ref{tab:e1} and Fig.~\ref{fig:e1} summarize E1. Each strategy completes the required procedure in its five observed runs. T has a shorter mean completion time and a smaller time SD than C (\pmsd{12.897}{0.041}\,s versus \pmsd{13.420}{2.630}\,s), and their mean excess integrals are 0.125 and 1.440\,\Ns, respectively; R has zero observed excess in all five runs. Four C runs complete in 11.7--12.9\,s with $\Jex\le0.431$\,\Ns, whereas the fifth (C5) takes 18.0\,s with 6.41\,\Ns{} and a peak force of 40.2\,N; it remains in the C statistics. An additional diagnostic execution of C after the comparison (11.7\,s, 0.47\,\Ns) did not reproduce the longer execution and is not included; one additional execution does not show that the variability is resolved.

R's mean completion time of \pmsd{24.840}{1.321}\,s depends on its path time parameterization and on approach, exit, and contact synchronization, not on processing alone; its measured XY speed during the successful pass is \pmsd{10.841}{0.088}\,mm/s. The comparison is therefore not a matched measured-speed comparison and does not establish an imitation-learning advantage at matched speed. The outcomes establish procedure execution and different time--force characteristics; they do not measure ink-removal success or surface quality.

\begin{table}[t]
\caption{E1 strategy summary (mean $\pm$ sample SD, $n=5$ per cell). R is a separately collected cohort; T and C come from one session.}
\label{tab:e1}
\centering
\footnotesize
\setlength{\tabcolsep}{4pt}
\begin{tabular}{@{}llccc@{}}
\toprule
 & Strategy and force interface & Done & Time (s) & $\Jex$ (\Ns) \\
\midrule
R & Rule path, $+18$\,N recipe & 5/5 & \pmsd{24.840}{1.321} & \pmsd{0.000}{0.000} \\
T & Replay of episode 29 & 5/5 & \pmsd{12.897}{0.041} & \pmsd{0.125}{0.254} \\
C & Force-conditioned policy & 5/5 & \pmsd{13.420}{2.630} & \pmsd{1.440}{2.785} \\
\bottomrule
\end{tabular}
\end{table}

\subsection{E2: Force-Information Ablation}
\label{sec:e2}

\subsubsection{Setup}
E2 compares models A, B, and C of Table~\ref{tab:contracts} under the shared execution environment. The A/B comparison changes both the action dimension and the learned reference schedule; the B/C comparison retains the action and history architecture while changing the force-conditioning information. All three are independently trained single-seed checkpoints. Fifteen attempts were executed, five per condition, in the order A, then B, then C; the origin is supplied per run through the existing interface. The E2 statistics are computed from feedback logs recorded at approximately 18\,Hz under a 20\,Hz logging cap, whereas E1 uses receipt-event records at approximately 125\,Hz. The outcome is operator based: the recorded window ends at the first operator finish request, and completion follows the field report of the operator, including a later field correction for attempt A4. The recorded software events of A4 are an operator finish request followed by the normal stop path, but the operator reported that the tool had remained in contact rather than progressing to release and interrupted the attempt after 28.75\,s. With this correction, A4 is counted as incomplete, has no completion time, and remains in the all-attempt statistics.

\subsubsection{Results}
\begin{figure*}[t]
\centering
\includegraphics[width=\textwidth]{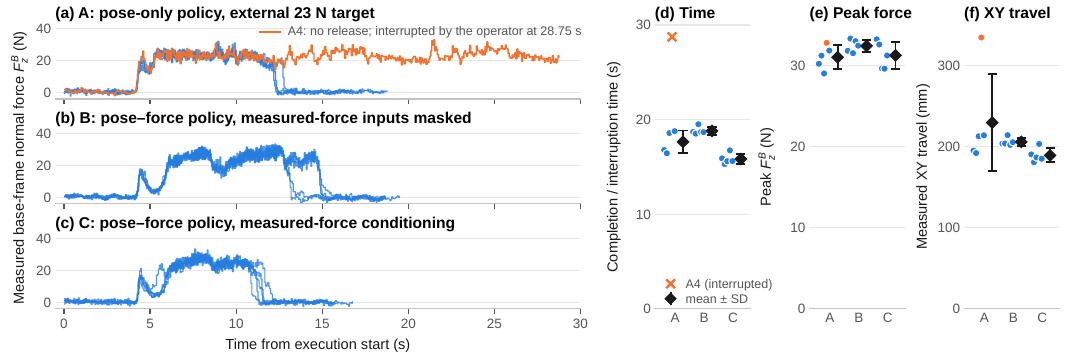}
\caption{E2 force-information ablation. (a)--(c) Measured robot-base normal force of all 15 attempts from execution start to the first operator stop request; each thin line is one attempt, and the interrupted attempt A4 is drawn in orange. (d)--(f) Per-attempt values (dots, in run order; A4 in orange) with mean $\pm$ sample SD. The time summary in (d) uses completed attempts only; peak force and XY travel include all five attempts per condition.}
\label{fig:e2}
\end{figure*}

Table~\ref{tab:e2} and Fig.~\ref{fig:e2} report all attempts. A has four completed attempts and one interrupted attempt; B and C have five completed attempts each. The completed A intervals average \pmsd{17.65}{1.20}\,s ($n=4$), whereas its all-attempt interval to the stop request averages \pmsd{19.87}{5.07}\,s ($n=5$). The completed intervals of B and C are \pmsd{18.81}{0.40}\,s and \pmsd{15.83}{0.56}\,s. The B--C mean difference is 2.98\,s, i.e., a 15.8\% shorter mean operator-based completion interval for the force-observing policy. This describes the recorded timing difference between separately trained checkpoints; it does not establish a causal productivity improvement, equal material removal, or a general benefit across every measure, and the configurations show no monotonic improvement from A through B to C.

The mean measured peaks are similar in scale across A, B, and C, and C is not below A in the group mean. The whole-window mean force and the XY travel are lower for C in this cohort. The shorter contact interval of C (time with $\FzB\ge3$\,N in Table~\ref{tab:e2}) and different approach and exit timing can explain part of those differences, so a lower mean force is not interpreted as more accurate force regulation or more effective material processing. In A4, the measured mean $\FzB$ is 19.456\,N and the interval with recorded force at or above 3\,N is 24.564\,s, which is consistent with prolonged loading (Fig.~\ref{fig:e2}a); the trace does not independently establish why the transition failed. The dispersion of B's contact-gate transition count is strongly influenced by one attempt (B4) with 38 recorded changes; rapid gate transitions are a software contact diagnostic, not a count of physical impacts.

\begin{table*}[t]
\caption{E2 force-information ablation (mean $\pm$ sample SD), with A4 corrected to an incomplete release and operator interruption. Completion time uses completed attempts ($n=4$ for A, $n=5$ for B and C); all other columns use all five attempts per condition, including A4. Peak is the mean of the per-run measured peaks. The whole-window mean force includes approach and exit and is not a contact-only force-quality measure.}
\label{tab:e2}
\centering
\footnotesize
\setlength{\tabcolsep}{4.8pt}
\begin{tabular}{@{}llccccccc@{}}
\toprule
 & Policy and force reference & Done & Completion & Mean $\FzB$ & Peak $\FzB$ & XY travel & Time with & Gate \\
 & & & time (s) & (N) & (N) & (mm) & $\FzB\ge3$\,N (s) & transitions \\
\midrule
A & Pose-only; external 23\,N target & 4/5 & \pmsd{17.65}{1.20} & \pmsd{12.09}{4.14} & \pmsd{31.02}{1.46} & \pmsd{229.68}{59.50} & \pmsd{11.49}{7.31} & \pmsd{2.6}{0.9} \\
B & Pose--force; force inputs masked & 5/5 & \pmsd{18.81}{0.40} & \pmsd{11.40}{1.17} & \pmsd{32.42}{0.76} & \pmsd{205.84}{4.80} & \pmsd{10.08}{1.04} & \pmsd{12.4}{14.8} \\
C & Pose--force; measured-force conditioning & 5/5 & \pmsd{15.83}{0.56} & \pmsd{9.36}{0.48} & \pmsd{31.26}{1.66} & \pmsd{189.22}{8.60} & \pmsd{7.26}{0.38} & \pmsd{3.6}{1.7} \\
\bottomrule
\end{tabular}
\end{table*}

\subsection{E3: Spatial Transfer of the Learned Skill}
\label{sec:e3}

\subsubsection{Setup}
E3 reuses the same C checkpoint and normalizer without new teaching or retraining. N is the nominal placement, P1 translates the registered region, and D1 and D2 change its in-plane direction while retaining small center offsets (Table~\ref{tab:e3}). Position transfer uses center-relative XY and restoration to the live center; D1 and D2 additionally align the observation XY and the policy image to the teaching reference and inversely transform the generated XY (Fig.~\ref{fig:adapter}). The result therefore evaluates the policy together with its registration and direction adapter; it does not isolate a spontaneous rotation generalization of the policy.

\subsubsection{Image-Based Metric}
E3 measures the reduction of visible board-marker ink area on the registered surface from stored before/after photographs,
\begin{equation}
\mathrm{Removal}\,(\%)=100\,\frac{A_{\mathrm{before}}-A_{\mathrm{after}}}{A_{\mathrm{before}}},
\label{eq:removal}
\end{equation}
where $A_{\mathrm{before}}$ and $A_{\mathrm{after}}$ are segmented target-ink pixel areas in the same surface coordinates and fixed evaluation ROI. The segmentation is semiautomatic: a common gray threshold ($\text{gray}\le45/255$) is combined with saved manual annotations of the visible ink boundaries in the original $424\times240$ RGB images, which distinguish target ink from the tool, cable reflections, and existing plate writing. The initial visible stain outline with a six-pixel margin defines the fixed ROI, and residual ink and spreading within the ROI are counted even outside the initial ink mask. The normal pairs use photographs taken before the task and after the return to the home pose, and the evaluable pairs have identity registration, so that areas are counted in the original pixel coordinates without resampling. Means and SDs are calculated over run-level percentages without pooling pixels. A value of 100\% means that no residual black ink is detected at this resolution and criterion; no removal-success threshold is defined.

\subsubsection{Selection}
Each condition has five selected executions. The experiment is a selected development collection with retained retries, not a randomized controlled transfer study: N was executed in an earlier session than the other conditions, P1 combines earlier repeats (2 and 4) with repeats 1, 3, and 5, D1 is a complete five-run session with commanded-release confirmation (an earlier unguarded D1 session is excluded), and D2 includes a final confirmed retry of its fifth repeat. One D1 run (D1-4) was manually aborted. It has no photograph after the return; its interruption-time frame shows visible residual marking (483 visible ink pixels; initial area 700 pixels) and tool occlusion, so it remains among the five selected D1 runs but has no whole-stain removal value. The main evaluation thus contains 20 selected runs and 19 evaluable image pairs. A fifth condition (P2) was also executed five times, but every final photograph is tool-occluded; it has no removal values and is excluded from the main comparison. Hidden stain area is never estimated. Automatic procedural completion is not an inclusion criterion (the archived automatic procedure labels of the 25 executed runs are 8 completed and 17 observation-unavailable), and image evaluability is not a success rate.

\subsubsection{Results}
\begin{figure}[t]
\centering
\includegraphics[width=\columnwidth]{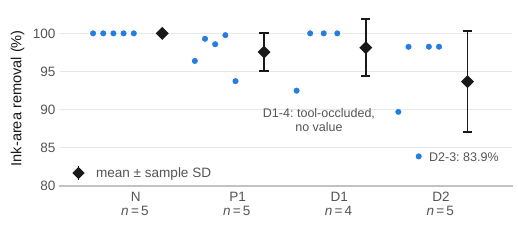}
\caption{E3 image-based ink-area removal of all 19 evaluable runs (dots, in run order) with condition means and sample SD. D1-4 has no point and no imputed value.}
\label{fig:e3removal}
\end{figure}

Table~\ref{tab:e3}, Fig.~\ref{fig:e3images}, and Fig.~\ref{fig:e3removal} report the image-area results. Condition means range from 93.67\% (D2) to 100.00\% (N). This is a range of condition means, not a lower bound for individual runs: the lowest individual observation is 83.879\% (D2-3). With the gray threshold changed to 40 or 50 and the annotations and ROI unchanged, the condition means are 100.000/100.000 (N), 97.912/96.914 (P1), 98.124/98.056 (D1), and 94.659/92.932\% (D2). The results support reuse of the same policy, together with task registration and the direction adapter, within the tested planar placements. They do not establish arbitrary-shape, curved-surface, or height robustness, superiority over rules or replay, or a causal contribution of force observation to spatial transfer.

\begin{table}[t]
\caption{E3 conditions and image-based removal (mean $\pm$ sample SD over image-evaluable runs). $\Delta X$, $\Delta Y$: registered center offset from nominal; $\Delta\theta$: direction change; these are registration values, not independent precision surface measurements. Image $n=4$ for D1 means four evaluable pairs, not a 4/5 success rate.}
\label{tab:e3}
\centering
\footnotesize
\setlength{\tabcolsep}{3.6pt}
\begin{tabular}{@{}lrrrccc@{}}
\toprule
 & $\Delta X$ & $\Delta Y$ & $\Delta\theta$ & Selected & Image & Removal \\
 & (mm) & (mm) & (deg) & $n$ & $n$ & (\%) \\
\midrule
N & $0.00$ & $0.00$ & $0.00$ & 5 & 5 & \pmsd{100.00}{0.00} \\
P1 & $+29.55$ & $+21.80$ & $0.00$ & 5 & 5 & \pmsd{97.55}{2.49} \\
D1 & $-1.06$ & $-1.36$ & $+42.17$ & 5 & 4 & \pmsd{98.12}{3.75} \\
D2 & $-0.75$ & $-3.53$ & $-31.03$ & 5 & 5 & \pmsd{93.67}{6.60} \\
\bottomrule
\end{tabular}
\end{table}

\begin{figure*}[t]
\centering
\setlength{\tabcolsep}{1.5pt}
\begin{tabular}{@{}c@{\hspace{3pt}}cccc@{}}
 & {\sffamily\scriptsize\bfseries N-1 (nominal)} & {\sffamily\scriptsize\bfseries P1-1 (translated)} & {\sffamily\scriptsize\bfseries D1-1 ($+42.17^{\circ}$)} & {\sffamily\scriptsize\bfseries D2-1 ($-31.03^{\circ}$)} \\[1pt]
\raisebox{0.9cm}{\rotatebox[origin=c]{90}{\sffamily\scriptsize Before}} &
\includegraphics[width=0.22\textwidth]{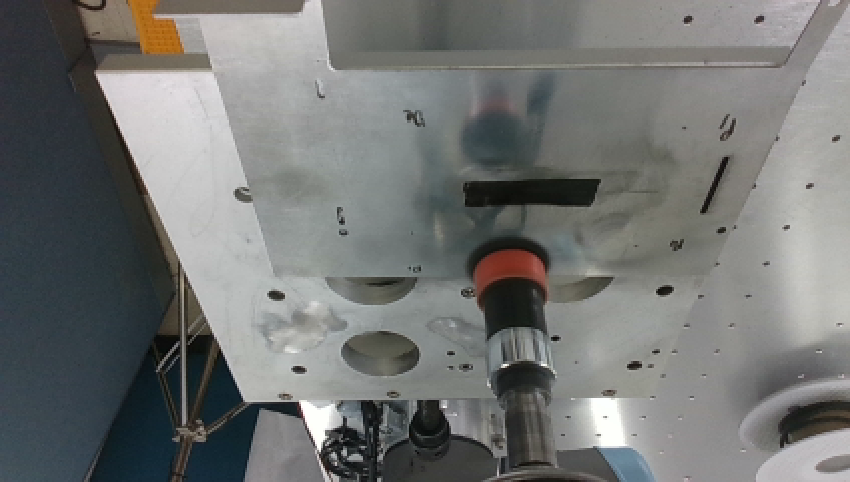} &
\includegraphics[width=0.22\textwidth]{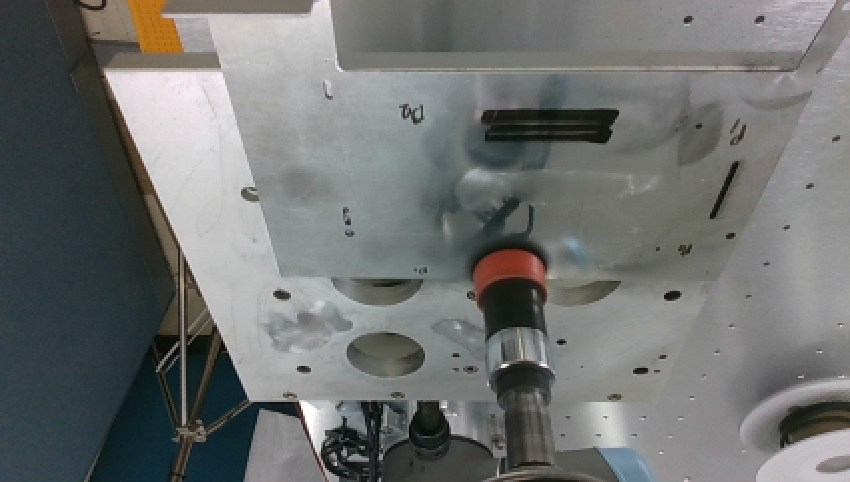} &
\includegraphics[width=0.22\textwidth]{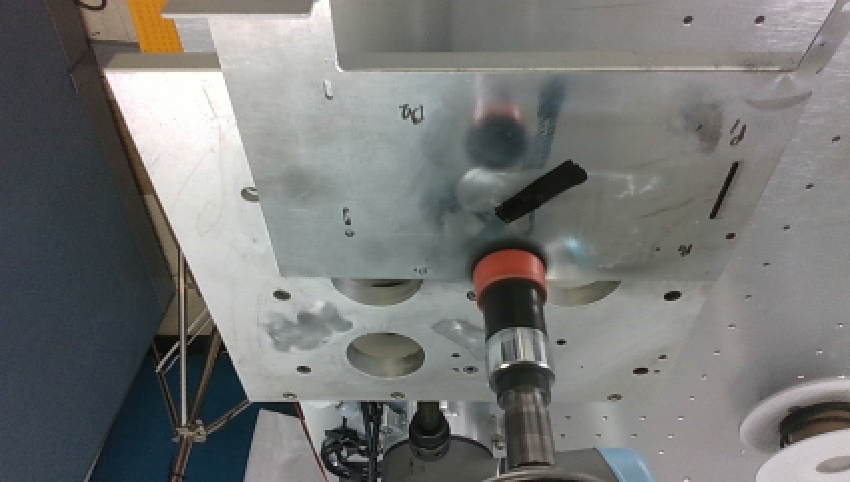} &
\includegraphics[width=0.22\textwidth]{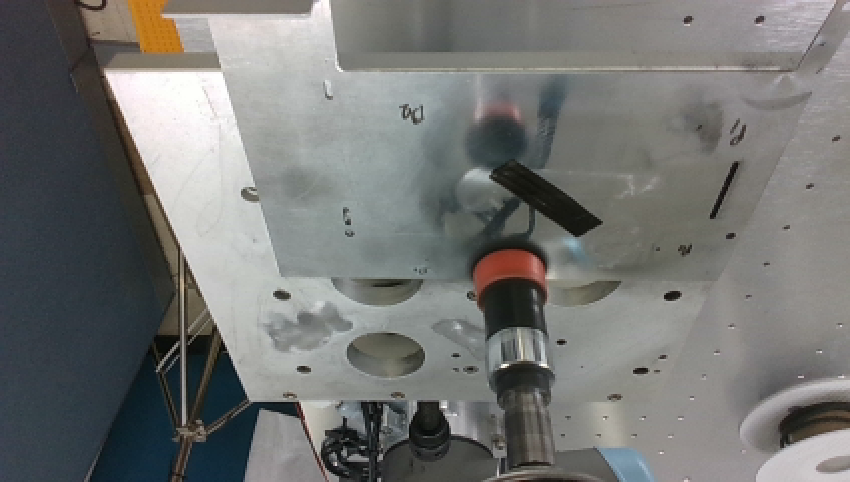} \\
\raisebox{0.9cm}{\rotatebox[origin=c]{90}{\sffamily\scriptsize After}} &
\includegraphics[width=0.22\textwidth]{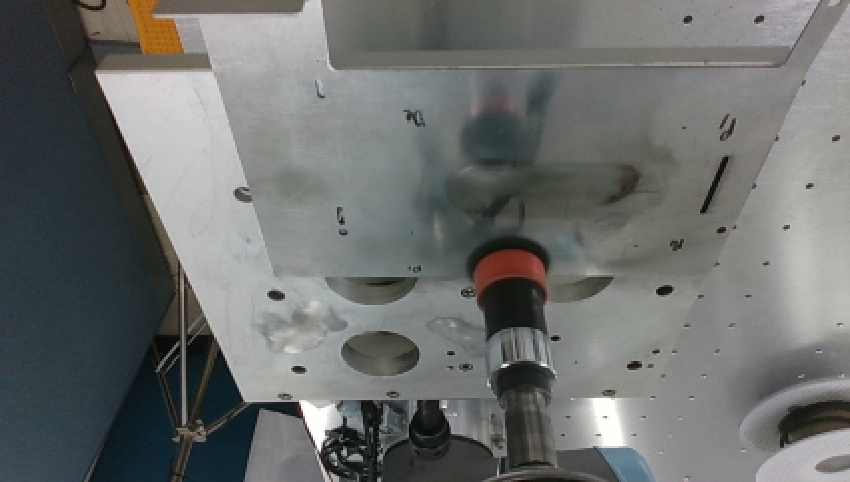} &
\includegraphics[width=0.22\textwidth]{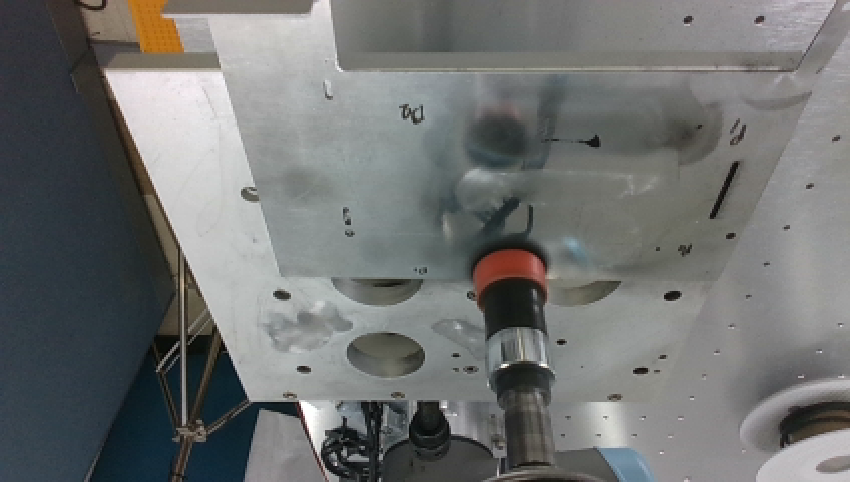} &
\includegraphics[width=0.22\textwidth]{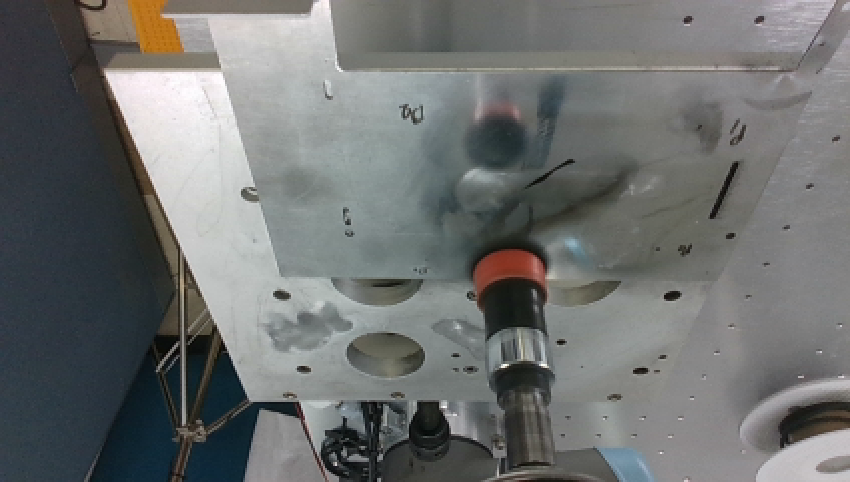} &
\includegraphics[width=0.22\textwidth]{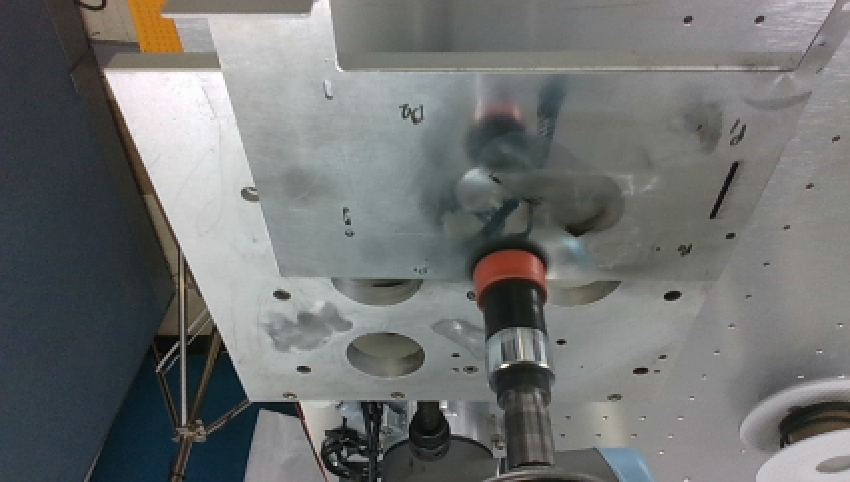} \\
\end{tabular}
\caption{Before/after photographs of the first selected run of each main E3 condition (original $424\times240$ RGB, enlarged). The segmented target-ink area changes from 837 to 0 pixels (N-1), 858 to 31 pixels (P1-1), 546 to 41 pixels (D1-1), and 768 to 79 pixels (D2-1).}
\label{fig:e3images}
\end{figure*}

\section{Discussion and Limitations}
\label{sec:discussion}

\subsection{What the Implemented Connection Establishes}
The principal result is an implemented connection between a human-specified local task and an executable motion--force skill. The teaching representation supplies pose, loading, and timing together; the policy consumes observations and generates that same kind of sequence; and the common executor and existing contact controller make the output actionable on the robot. E1 shows that the learned provider completes contact, the required loaded traversal, and exit through the same interface as rules and replay, with different execution characteristics: replay is faster on average and less dispersed in time than the policy, and the policy has greater mean excess-force exposure. The nominal task is narrow, with a specified region, a single demonstrated direction, a fixed setup, and an existing lower-level controller, and under those conditions a prescribed strategy has a strong opportunity to work well. Replay reuses a full force-inclusive episode and its timing, which makes it a substantive alternative rather than a deliberately impoverished baseline. R's longer interval reflects its constructed strategy, time parameterization, and contact synchronization, not an intrinsic limitation that all rules must be slower. Imitation learning is used here to represent the demonstrated temporal relationship between motion and target force as an observation-conditioned generator, not as a necessary condition for completing the fixed task.

\subsection{Force Output and Force Observation}
Target-force learning allows the reference sequence to express a changing load, including a departure from a constant recipe, whereas measured-force observation provides information about the interaction that occurred rather than the load merely requested. In E2, the force-observing policy has a shorter operator-based completion interval than the force-masked policy, and the only incomplete release transition occurs with the pose-only policy. One interrupted attempt does not identify missing force output as the cause: the generated motion, the external constant-force interface, the mechanical state, and timing can all contribute. The magnitude of the force peaks also limits an uncomplicated advantage claim, since C does not reduce the E2 mean peak below A and has greater E1 excess exposure than R and T. Because the executor suppresses tangential force commands, the nine-dimensional learned action should not be described as a physically demonstrated three-axis force-tracking capability.

\subsection{Spatial Reuse}
Learning position around a stain center and handling the stain direction explicitly at the policy boundary lets a single-direction movement pattern be reused at registered placements. Since $z$, tool orientation, and force are not rotated and the image adaptation is an in-plane warp about the interaction region, the mechanism transfers the planar movement pattern without claiming complete pose--wrench equivariance or arbitrary-view invariance. The E3 observations characterize the combined policy and adapter in the tested planar arrangement. The experiments evaluate the observation path as a whole and do not isolate whether the appearance of the mark, the pose, or the force carries most of the decisions of the policy.

\subsection{Limitations}
A completed traversal, an operator-reported completion, and a reduced image stain are complementary observations with separate definitions. The E3 metric quantifies visible ink area for its own cohort; it cannot establish removal quality in E1 or E2, and marker disappearance does not measure metal depth, mass, roughness, or micro-scratch restoration. Arbitrary shapes, curved surfaces, and height changes remain outside the evaluated scope.

There is one training seed per learned condition, and the cohorts are small; sample SDs establish neither statistical significance nor equivalence. In E1, R was collected on a separate date. E2 runs A, then B, then C with separate checkpoints, and the A/B comparison also changes the action dimension and the composition of the force target; setup, execution order, and operator timing remain possible contributors to the observed differences. E3 is a selected development collection with retained retries, and its image analysis is post hoc and semiautomatic with saved manual boundary annotations. Its conditions also use different return and termination implementations, so durations or path lengths are not treated as a controlled removal-efficiency ranking. Finally, the controller-applied force target is not recorded, which prevents force-tracking-error claims, and the training and inference force inputs keep different axis conventions.

\section{Conclusion}
\label{sec:conclusion}

Local robotic polishing requires a strategy for movement, contact loading, and time within a selected region. Human region specification supplies the spatial task but does not by itself determine that temporal strategy. We addressed the resulting skill-generation problem through paired motion--force teaching, observation-conditioned sequence learning with conditional flow matching, and a common robot execution interface. Tool position is learned relative to a frozen stain center and paired with orientation and target force in one sequence, and a direction adapter aligns the live XY position and the policy image and then restores the generated XY path.

For the fixed task, rules, force-inclusive replay, and the conditioned policy each completed the contact--loaded-pass--exit procedure in all five runs; replay had a shorter mean completion time and smaller dispersion, and the policy had greater mean excess-force exposure. Among the force-information configurations, the force-observing policy had a 2.98\,s (15.8\%) shorter mean operator-based completion interval than the force-masked policy, with five completed attempts each, while the pose-only policy completed four of five attempts; timing and force exposure differed across the configurations without a monotonic improvement from A through B to C. Reused at registered planar placements without new teaching or retraining, the same policy with its registration and direction adapter gave mean board-marker area reductions of 100.00, 97.55, 98.12, and 93.67\% in the four conditions, measured on the 19 evaluable image pairs of 20 selected runs. Together, the evaluations establish an executable learned motion--force skill, observed force-information differences, and registered planar reuse with image-area evidence, while rules and replay retain their demonstrated value for the fixed task. Metal surface restoration, arbitrary geometry, and height robustness are not established by these experiments.

\begin{figure*}[t]
\centering
\includegraphics[width=\textwidth]{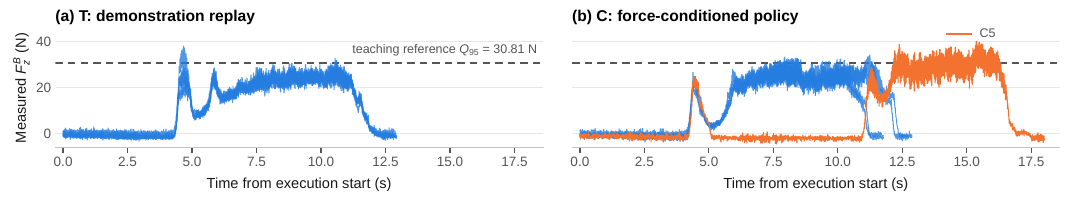}
\caption{E1 measured robot-base normal force of the ten T and C runs, from execution start to first completion. The dashed line is the teaching reference $Q_{95}$ of \eqref{eq:jexcess}. C5 (orange) remains in the C statistics.}
\label{fig:e1traces}
\end{figure*}

\appendix[Individual Run Outcomes]
Table~\ref{tab:runs} lists individual run outcomes of the three experiments, and Fig.~\ref{fig:e1traces} shows the measured force of the T and C runs of E1. In C5, the first contact is confirmed at 4.46\,s, one contact loss is recorded, and the required loaded pass completes at 16.49\,s. These stage observations describe the trace; they do not establish a failure mechanism.

\begin{table*}[t]
\caption{Individual run outcomes. E1: completion time, excess-force integral, and peak $\FzB$ (order: position in the shuffled session; R was collected separately). E2: operator-based completion interval; for the interrupted attempt A4, the interval to the stop request. E3: segmented target-ink areas before and after execution (pixels) and removal (\%). Run labels are per experiment: C1--C5 of E1 and of E2 are different executions.}
\label{tab:runs}
\centering
\scriptsize
\setlength{\tabcolsep}{3.4pt}
\begin{tabular}[t]{@{}lcccc@{}}
\toprule
\multicolumn{5}{@{}l}{\textbf{E1}}\\
Run & Order & Time (s) & $\Jex$ (\Ns) & Peak (N) \\
\midrule
R1 & -- & 22.481 & 0.000 & 21.49 \\
R2 & -- & 25.319 & 0.000 & 22.00 \\
R3 & -- & 25.520 & 0.000 & 20.54 \\
R4 & -- & 25.458 & 0.000 & 22.73 \\
R5 & -- & 25.420 & 0.000 & 20.94 \\
\midrule
T1 & 1 & 12.828 & 0.037 & 32.85 \\
T2 & 4 & 12.908 & 0.001 & 30.96 \\
T3 & 9 & 12.896 & 0.580 & 38.24 \\
T4 & 11 & 12.920 & 0.010 & 31.91 \\
T5 & 15 & 12.931 & 0.000 & 30.43 \\
\midrule
C1 & 3 & 11.694 & 0.048 & 32.89 \\
C2 & 6 & 12.876 & 0.431 & 34.35 \\
C3 & 8 & 12.740 & 0.237 & 33.43 \\
C4 & 12 & 11.766 & 0.068 & 32.65 \\
C5 & 14 & 18.024 & 6.413 & 40.21 \\
\bottomrule
\end{tabular}
\hspace{4.5mm}
\begin{tabular}[t]{@{}llc@{}}
\toprule
\multicolumn{3}{@{}l}{\textbf{E2}}\\
Run & Outcome & Interval (s) \\
\midrule
A1 & completed & 16.787 \\
A2 & completed & 16.445 \\
A3 & completed & 18.581 \\
A4 & interrupted & 28.750 \\
A5 & completed & 18.777 \\
\midrule
B1 & completed & 18.690 \\
B2 & completed & 18.511 \\
B3 & completed & 19.508 \\
B4 & completed & 18.693 \\
B5 & completed & 18.671 \\
\midrule
C1 & completed & 15.902 \\
C2 & completed & 15.297 \\
C3 & completed & 15.597 \\
C4 & completed & 16.751 \\
C5 & completed & 15.618 \\
\bottomrule
\end{tabular}
\hspace{4.5mm}
\begin{tabular}[t]{@{}lccc@{}}
\toprule
\multicolumn{4}{@{}l}{\textbf{E3} (N, P1)}\\
Run & Before & After & Removal \\
\midrule
N-1 & 837 & 0 & 100.000 \\
N-2 & 879 & 0 & 100.000 \\
N-3 & 699 & 0 & 100.000 \\
N-4 & 697 & 0 & 100.000 \\
N-5 & 712 & 0 & 100.000 \\
\midrule
P1-1 & 858 & 31 & 96.387 \\
P1-2 & 846 & 6 & 99.291 \\
P1-3 & 772 & 11 & 98.575 \\
P1-4 & 846 & 2 & 99.764 \\
P1-5 & 799 & 50 & 93.742 \\
\bottomrule
\end{tabular}
\hspace{4.5mm}
\begin{tabular}[t]{@{}lccc@{}}
\toprule
\multicolumn{4}{@{}l}{\textbf{E3} (D1, D2)}\\
Run & Before & After & Removal \\
\midrule
D1-1 & 546 & 41 & 92.491 \\
D1-2 & 676 & 0 & 100.000 \\
D1-3 & 680 & 0 & 100.000 \\
D1-4 & 700 & -- & -- \\
D1-5 & 798 & 0 & 100.000 \\
\midrule
D2-1 & 768 & 79 & 89.714 \\
D2-2 & 738 & 13 & 98.238 \\
D2-3 & 794 & 128 & 83.879 \\
D2-4 & 743 & 13 & 98.250 \\
D2-5 & 684 & 12 & 98.246 \\
\bottomrule
\end{tabular}
\end{table*}

\bibliographystyle{IEEEtran}
\bibliography{refs}

\end{document}